\pdfoutput=1
\documentclass[pdflatex,sn-mathphys-num]{sn-jnl}

\usepackage{graphicx}
\usepackage{subcaption}
\usepackage{graphicx}%
\usepackage{multirow}%
\usepackage{amsmath,amssymb,amsfonts}%
\usepackage{amsthm}%
\usepackage{mathrsfs}%
\usepackage[title]{appendix}%
\usepackage{xcolor}%
\usepackage{textcomp}%
\usepackage{manyfoot}%
\usepackage{booktabs}%
\usepackage{algorithm}%
\usepackage{algorithmicx}%
\usepackage{algpseudocode}%
\usepackage{listings}%
\usepackage{float}%
\usepackage{makecell}%
\usepackage{placeins}

\theoremstyle{thmstyleone}%
\theoremstyle{thmstyletwo}%

\theoremstyle{thmstylethree}%

\begin{document}

\title[Advances in Visual Document Retrieval]{Advances in Visual Document Retrieval: Architectures, Benchmarks, and Challenges}


\author*[1]{\fnm{Pranshu} \sur{Chaurasia}}\email{pranshuorian001@gmail.com}

\author[2]{\fnm{Bhupati Bhupen Singh} \sur{Mohanta}}\email{bhupatibsmohanta@gmail.com}

\author[3]{\fnm{Rohan Antony} \sur{Viji}}\email{rohanviji@gmail.com}
\author[1]{\fnm{Nilanjan} \sur{Adhikari}}\email{nilanjanadhikari889@gmail.com}

\author[4]{\fnm{Praveen Kumar} \sur{Gupta}}\email{praveenkgupta@rvce.edu.in}
\author[5]{\fnm{Prashant Kumar} \sur{Gupta}}\email{prashant.guptaph@gmail.com}

\affil*[1]{\orgdiv{Data Scientist (Socgen AI)}, \orgname{Societe Generale Global Solution Centre, Bengaluru, India}}

\affil[2]{\orgdiv{Member Technical Staff II}, \orgname{Nielsen Media India Private Limited, Bengaluru, India}}

\affil[3]{\orgdiv{Elektrotechnik-Elektronik-Informationstechnik}, \orgname{Friedrich-Alexander-Universität, Germany}}

\affil[4]{\orgdiv{Department of Biotechnology}, \orgname{RV College of Engineering, Bengaluru, India}}

\affil[5]{\orgdiv{Associate Professor}, \orgname{Om Sai Vindhya College of Pharmacy, Tisuhi, Marihan, Mirzapur, India}}


\abstract{Visually rich documents, such as annual reports or scientific papers, encode meaning not only in text, but also in layout, tables, and figures, whose information is not completely extracted with OCR (Optical Character Recognition) inclusive pipelines. Traditional retrieval pipelines that depend on OCR, layout detection, and text chunking are inherently lossy, discarding or distorting exactly the visual evidence that users need. This book chapter discusses the emerging field of Visual Document Retrieval (VDR), which bypasses OCR entirely by embedding document page images directly through vision-language models. We trace the progression from text embeddings through layout-aware models (LayoutLM), contrastive vision-language alignment (CLIP), OCR-free document understanding (Donut), and few-shot multimodal reasoning (Flamingo). We then present a detailed analysis of three architectural approaches that define the current design space. Multi-vector late interaction (ColPali and derivatives) retains per-patch embeddings for fine-grained matching. Dense single-vector embedding (DSE family) compresses each page into a single vector, and unified dual-mode retrieval (jina-embeddings-v4) supports both from a single model. We compare these models on the different benchmarks. We identify persistent challenges, including limited sub-page grounding, multilingual degradation, and a significant gap between visual and textual reranking effectiveness. We conclude by surveying six research frontiers likely to shape the next generation of visual document retrieval.}




\maketitle

\section{Introduction}\label{sec1}

In both industry and academia, unstructured documents such as annual reports, financial reports, scientific literature and manuals act as the primary sources for numerous organizational workflows and research pipelines. Unstructured documents such as PDFs are “visually authored” artifacts in which critical information is encoded in layout, typography, tables, figures, and reading order, not only in the literal text string \cite{ref1_colpali}. 
Historically, the standard approach for processing visually rich documents has been “text-first” that is extract the text, index the text and apply text retrieval to query it later. Traditional "text-first" architectures rely on OCR, parsing, and chunking steps that are inherently structurally lossy and prone to extraction noise. These errors inevitably cascade, rendering classic document RAG (Retrieval-Augmented Generation) pipelines brittle and degrading both retrieval and generation quality \cite{ref3_ma2024_dse} \cite{ref4_zhang2024_ocr_hinders_rag}. For a model to properly map the reading order of the document it is utmost important to capture essential structural semantics. In case a model fails to capture the reading order, it will inevitably result in failure of subsequent downstream tasks \cite{ref2_zhang2024_modeling_layout_reading_order}. To address these limitations, document retrieval is undergoing its most significant architectural shift in decades. The traditional approach is now being replaced by “vision-first" retrieval, an alternative method that prioritizes preserving the original page visuals as well as structural integrity \cite{ref1_colpali, ref5_biswas2025_nvidia_pdf_extraction} for document query.

\subsection{Visual Document Retrieval: What Makes “Documents" Different: Unstructured Document vs. Natural Images}

In Visual Document Retrieval (VDR), documents operate as visually rich structured artifacts. Here, critical information is encoded across a two-dimensional space via text, spatial layouts, graphical elements, and font variations \cite{ref1_colpali}. Documents are deliberately structured artifacts that differ fundamentally from natural images \cite{ref6_ding2024_vrdu_survey}. Annual reports and scientific papers group meaning together through typographic hierarchy, reading order, and other schematic designs. Specifically, headings establish structural hierarchy, captions relate to the figures, and tables project an information \cite{ref7_pfitzmann2022_doclaynet}. Interpreting a single page of an annual report, for example, requires understanding of data table, a labelled bar chart, referenced text, and corresponding footnotes. Because these spatial relationships are fundamental to accurate comprehension, layout analysis serves as a critical prerequisite for document parsing. As a result, models trained on limited layout distributions experience significant performance degradation when challenged with the structural diversity of real-world documents \cite{ref7_pfitzmann2022_doclaynet}. In natural image search, a user queries for a visual concept (e.g., a dog on a beach), and the model finds images depicting that concept but in document retrieval, the relevant information is often not a visual concept but an information bearing entity such as a specific table row, a chart region, a footnote or a caption tied to a diagram \cite{ref1_colpali} \cite{ref9_dong2025_mmdocir} \cite{ref8_loison2026_vidore_v3}.

\subsection{Motivation: Visually rich/Unstructured documents encode meaning in layout, not just text}
Modern organisations store Visually rich/Unstructured documents in PDF format such as financial statements, ESG (Environmental, Social, and Governance) reports, technical manuals, regulatory filings, scientific papers, and slide decks. The PDF format is widely used because it preserves visual layout and presentation, making it a standard container for high-value information exchange.  Consider a financial analyst searching for the year over year revenue trend in an annual report. The answer may reside in a bar chart whose axis labels, legend mappings, and visual proportions collectively encode the information which an OCR is unable to capture or a compliance officer querying a regulatory manual for a design. The relevant evidence might be present in a specific cell in a table whose meaning depends on its column header, row context, and a footnote exception that qualifies the value. These are not unique cases there is a large variability across real-world documents and referring these documents manually consume a lot of time or if ingested into retrieval pipelines which deal only with extracted text, the pipelines might discard or distort exactly the evidence that users care about verifying and citing. This motivates approaches that preserve the “page as authored” that is if the evidence users care about is embedded in tables, figures, then “vision-first" retrieval appears as pragmatic alternative that prioritizes representations preserving the original page visuals and structural integrity to provide the relevant information \cite{ref1_colpali, ref5_biswas2025_nvidia_pdf_extraction}.

\subsection{Why “Classic RAG" Breaks on Visually Rich Documents}
The classical Retrieval-Augmented Generation (RAG) pipeline for documents typically follows a rigid design which include parsing the image, OCR extraction, text chunking, text embedding, retrieval of relevant text, and finally generation. While The pipeline works well for plain text, this architecture breaks down on visually rich documents due to the following reasons:

\subsubsection{Brittle and Lossy Preprocessing in OCR}
An OCR model might fail to extract the relevant context which might include character recognition and word segmentation to reading-order determination and layout detection.  These errors cascade through the pipeline and fundamentally degrade the performance of downstream tasks. For example, research evaluating OCR impacts on RAG via OHRBench (OCR Hinders RAG Benchmark) \cite{ref4_zhang2024_ocr_hinders_rag} demonstrated that current OCR models are often inadequate for building high quality knowledge bases. Similarly, Van Strien et al. \cite{ref10_vanstrien2020_ocr_quality} reported that Hill and Hengchen \cite{ref14_hill2019_dirty_ocr} noted critical quality threshold between 70\% and 80\% OCR accuracy, below which downstream NLP (Natural Language Processing) task performance collapses.This matters because the OCR threshold is a failure point built into text-based retrieval. A document must first become a reliable transcript before it can be searched. Visual document retrieval avoids that dependency by representing scanned pages from their images rather than from OCR text. Retrieval is therefore not exposed to the same cascade in which OCR errors become the tokens, features, or search terms used by the system. Poor image quality can still affect performance, but the specific OCR-threshold risk described above is removed. Lopresti \cite{ref11_lopresti2009_ocr_errors} further showed that minor extraction mistakes, such as period insertion errors, can induce spurious sentence boundaries that propagate downstream in over 90\% of cases.
OCR model brittleness is especially prevalent for multilingual and non-Latin script documents that is the dataset which it is not trained on. An OCR models trained primarily on English text perform substantially worse on mixed-script documents or might fail outright \cite{ref13_kim2022_donut} . The MIRACL-VISION benchmark \cite{ref12_osmulski2025_miracl_vision} reveals that vision-based retrieval models lag significantly in the language which they are not trained on. Still, text-based alternatives that depend on OCR models introduce their own specific errors. Consequently, models like Donut \cite{ref13_kim2022_donut} explicitly motivate OCR-free design to bypass the inflexibility, and cascading error propagation inherent to legacy OCR pipelines.

\subsubsection{Chunking Fractures Document Semantics}
Even when an OCR inclusive pipeline successfully extracts text information, the subsequent chunking stage might introduce another set of failures. Standard chunking strategies are optimized for linear prose, whereas visually rich documents encode meaning across spatially distributed elements. When a pipeline chunks an extracted text, it severs critical dependencies that is a table header is dissociated from the table values, a footnote is separated from the targeted context, and multi-column reading order is scrambled. For example, if a token chunker splits a safety table from a manual, the column header of the table “voltage limits” might be embedded entirely separately space from the value of the table.  If a user tries to query any particular information pertaining to that table, then the vectors do not include the complete evidence required to answer a user query.  Furthermore, fixed-size chunking destroys document-level links and cross-references, such as “see Figure 3" or “Table 2 continued."  RAG-Anything \cite{ref15_guo2025_rag_anything} and benchmarks like ViDoRe v2 \cite{ref16_mace2025_vidore_v2} explicitly highlight these complex scenarios, validating that retrieved context must preserve structure rather than treating chunks as independent bags of text. The Document Screenshot Embedding \cite{ref3_ma2024_dse} similarly notes that segmenting visually rich documents invariably leads to information loss.

\subsubsection{Non-Textual Evidence is Invisible}
Text centric pipelines have a fundamental blind spot that is the pipelines lack the fundamental ability to understand non-text based information. For example, scientific figures, financial bar charts, engineering diagrams are entirely omitted by standard text-based NLP pipelines MIRACL VISION paper \cite{ref12_osmulski2025_miracl_vision} mentions that documents with complex layout and visual elements cannot be perfectly represented in text form. As a result, classic RAG with text only design, may retrieve text which might be irrelevant to the query while missing the decisive visual evidence present in the document necessary for accurate, grounded generation.
Any pipeline which includes visual document retrieval substantially mitigates this limitation. VisRAG \cite{ref17_yu2025_visrag} demonstrated that embedding document pages directly as images eliminates parsing loss, yielding 20--40\% higher end-to-end performance across diverse datasets. VDocRAG \cite{ref18_tanaka2025_vdocrag} and recent surveys on multimodal document understanding \cite{ref6_ding2024_vrdu_survey} \cite{ref19_ding2025_mllm_vrdu_survey} corroborate this finding, establishing that bypassing OCR in the pipelines prevents the accumulation of layout errors, an effect particularly on complex or low-quality documents. Technical reports from vector database platforms, including Qdrant \cite{ref20_qdrant_pdf_retrieval_tutorial} and Vespa \cite{ref21_bergum2024_scaling_colpali}, document that multi-vector embeddings require non-trivial optimization, specifically “phased retrieval and quantization”, to achieve efficient operation at production scale.

\par

This chapter positions Visual Document Retrieval as the retrieval layer required to make document RAG reliable on real-world documents not by replacing RAG, but by improving the evidence acquisition step so that the generator receives visually grounded, structure-preserving context. 

\section{Background: Retrieval Fundamentals and Foundation Models}\label{sec:background}
\begin{figure}[htbp]
    \centering
    \includegraphics[width=1.0\textwidth]{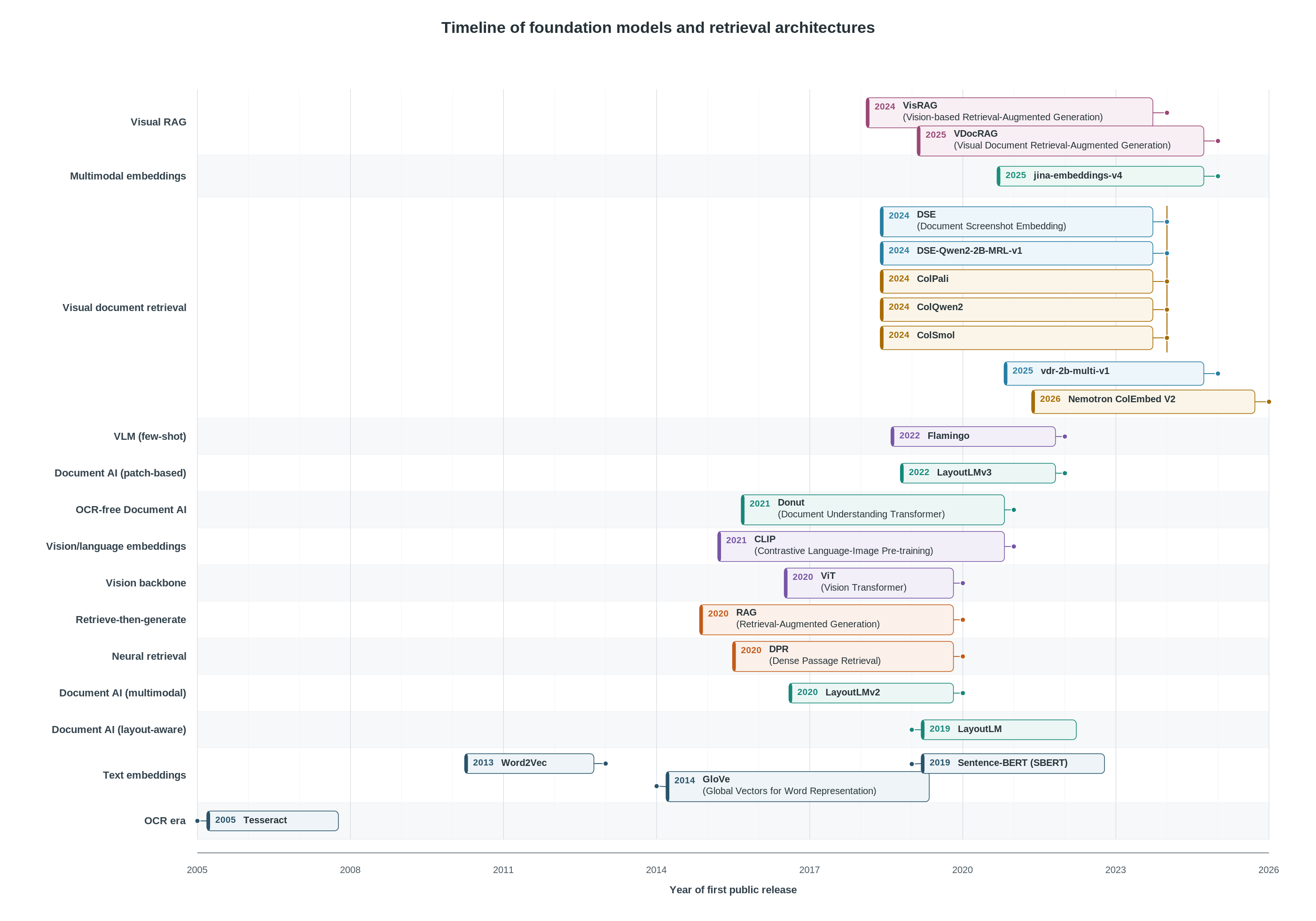}
    \caption{A comprehensive timeline of foundational models \& Retrieval Methods}
    \label{fig:figure_1}
\end{figure}

Before examining modern visual document retrieval, it is essential to understand the retrieval primitives, the foundation models that set the stage for visual document retrieval. This section traces the progression from sparse text matching through dense embeddings, classical OCR, the layout-aware era, contrastive vision-language alignment, OCR-free document understanding, and finally, few-shot multimodal reasoning. Each addressed a specific bottleneck that constrained document retrieval and understanding. Figure~\ref{fig:figure_1} provides a comprehensive timeline of all foundation models discussed, tracing the architectural evolution from early text representations to modern visual document retrieval.

\subsection{Text Embeddings and Similarity}
The foundation of modern retrieval is the idea that words can be represented as vectors in continuous space. Word2Vec \cite{ref22_mikolov2013_word2vec} introduced the Continuous Bag-of-Words (CBOW) and Skip-gram models to learn distributed word representations, mapping semantically similar words to nearby points in a vector space. While these methods captured word-level semantics, they produced static embeddings lacking context sensitivity.
\par
Sentence-BERT (SBERT) \cite{ref24_reimers2019_sentencebert} motivates embedding-based semantic search by contrasting cross-encoder BERT (Bidirectional Encoder Representations from Transformers) similarity with SBERT embeddings. SBERT uses tied-weight (siamese) encoders and mean pooling to produce fixed-size sentence embeddings. Where vanilla BERT cross-encoders require feeding both sentences simultaneously (making pairwise comparison of 10,000 sentences take approximately 65 hours), SBERT reduced this to roughly 5 seconds by enabling pre-computed embeddings compared via cosine similarity. For retrieval, similarity between a query vector $q$ and a document vector $d$ is typically measured by cosine similarity:
\begin{equation}
\cos(q, d) = \frac{q \cdot d}{\lVert q \rVert \, \lVert d \rVert}
\end{equation}
which measures directional alignment independent of magnitude, with values in $[-1,+1]$.
\subsection{Sparse vs Dense Retrieval}
Sparse Retrieval (SR) maps a document to a mathematically sparse vector that is , this vector usually corresponds directly to the entire vocabulary of the language, meaning the vast majority of its values are zero. Historically, developers built these vectors using traditional Bag-of-Words methods like TF-IDF (Term Frequency-Inverse Document Frequency) or BM25 \cite{ref25_robertson2009_bm25}, simply counting the words that physically appeared on the page. In these approaches, a concept might be highly relevant but missed entirely if the exact keyword is absent. For example, a webpage could be deeply focused on “puppy kibble" and “canine nutrition" without ever explicitly typing the word “dog". By predicting and inserting these missing but highly relevant terms into the sparse vector, modern neural models make document retrieval significantly more intuitive and resilient. As noted in the ColPali paper, BM25 and TF-IDF-based statistical methods remain widely used in document retrieval due to their simplicity and efficiency.
\par
Dense Retrieval takes a fundamentally different approach by encoding a document into one or more dense vectors. Today, developers typically achieve this using the encoder portion of a pre-trained language model, like DistilBERT or T5. Instead of mapping to a massive vocabulary of individual words, these models compress the core semantic meaning of the text into a shorter, continuous array of numbers. Because these representations are mathematically dense, relying on a traditional inverted index is no longer possible. An inverted index depends on the rarity of specific words to remain efficient, which does not apply when every document is represented by tightly packed numerical coordinates. To solve this routing challenge, Dense Retrieval relies on Approximate Nearest Neighbor (ANN) search methods. Dense Passage Retrieval (DPR) \cite{ref26_karpukhin2020_dpr} replaced sparse matching with two independent BERT-base encoders, one for queries and one for passages, with relevance computed as the dot product of their output vectors. DPR’s training combined “in-batch negatives” with “hard BM25 negatives”. Across several datasets, including Natural Questions, its top-20 retrieval accuracy exceeded BM25’s by 9 to 19 percentage points. These results show that dense representations can overcome the vocabulary mismatch that limits sparse retrieval.
\subsection{The OCR Foundation: Classical Pipelines and Error Cascades}
Optical Character Recognition (OCR) is a method that converts images of printed or handwritten text into machine-readable strings. Tesseract, the most widely used open-source OCR engine, was originally developed at Hewlett-Packard between 1985 and 1994, released as open source in 2005 \cite{ref28_smith2007_tesseract}. Despite many advances in modern OCR methods, OCR remains fundamentally lossy. Van Strien et al. \cite{ref10_vanstrien2020_ocr_quality} report that Hill and Hengchen \cite{ref14_hill2019_dirty_ocr} found a “critical OCR quality threshold between 70 and 80\%,” below which NLP pipeline accuracy collapses and above which results improve. They also recommend preferring high-quality OCR “ideally above 90\% and at least above 80\%” based on their results. OHRBench \cite{ref4_zhang2024_ocr_hinders_rag} introduced a benchmark “to evaluate OCR’s cascading impact on RAG pipelines” and identifies two OCR noise types, which include Semantic Noise and Formatting Noise \cite{ref4_zhang2024_ocr_hinders_rag}. The authors report that even the best OCR solutions show at least a 14\% performance gap compared to ground-truth structured data in their benchmark. The traditional reliance on Optical Character Recognition (OCR) comes with inherent limitations. When text extraction fails or scrambles the reading order, the downstream retrieval process inevitably suffers. This reality has driven the field to develop models that naturally understand the visual layout and spatial arrangement of a document, rather than just reading its raw, extracted text. Consequently, modern research is shifting heavily toward OCR-free strategies. By bypassing the fragile text-extraction phase and learning to process the document visually, these newer architectures ensure that complex layouts, tables, and nested structures are interpreted with much greater accuracy.
Table~\ref{tab:layoutlm_comparison_grid} summarizes the evolution and Comparison of the LayoutLM Family.

\subsection{The Layout-Aware Era: LayoutLM Family (Microsoft, 2020–2022)}
LayoutLM \cite{ref29_xu2020_layoutlm} was the first model to jointly pre-train text and layout information for document image understanding. Built upon the BERT architecture (~113M parameters for BASE), LayoutLM added 2D positional embeddings representing OCR-derived bounding box coordinates ($x_0, y_0, x_1, y_1$) normalized to a $[0, 1000]$ coordinate range \cite{ref29_xu2020_layoutlm}. Its total input representation combined text embeddings, 1D position embeddings, and these 2D layout embeddings. Pre-training on 11 million scanned documents from the IIT-CDIP Test Collection used Masked Visual-Language Modelling (MVLM) while preserving corresponding 2D positions, forcing the model to exploit spatial clues \cite{ref29_xu2020_layoutlm}. The key insight was that layout information alone dramatically improved document understanding. However, LayoutLM still depended on OCR and incorporated image features (from Faster R-CNN (Region-based Convolutional Neural Network)) only during fine-tuning, not pre-training \cite{ref29_xu2020_layoutlm}. LayoutLMv2 \cite{ref30_xu2021_layoutlmv2} proposes a multi-modal Transformer that integrates text, layout, and image “in the pre-training stage,” using a two-stream encoder and adding TIA (Text-Image Alignment)/TIM (Text-Image Matching) objectives. The paper states that its encoder and text embedding layer use the UniLMv2\cite{unilmv2} architecture and are initialized from UniLMv2. LayoutLMv3 \cite{ref31_huang2022_layoutlmv3} used a linear projection of 16×16 image patches in a ViT-style \cite{ref34_dosovitskiy2021_vit} architecture and introduced unified Masked Language Modelling, Masked Image Modelling (reconstructing discrete visual tokens), and Word-Patch Alignment objectives \cite{ref31_huang2022_layoutlmv3}. Despite these advances, the entire LayoutLM family remained dependent on OCR for text extraction, meaning all improvements were bound by OCR quality.


\begin{table}[htbp]
\centering
\caption{Evolution Comparison of the LayoutLM Family}
\label{tab:layoutlm_comparison_grid}
\small
\begin{tabular}{|p{2.5cm}|p{3.5cm}|p{4cm}|p{3.5cm}|}
\hline
\textbf{Feature} &
\textbf{LayoutLM (KDD 2020) \cite{ref29_xu2020_layoutlm}} &
\textbf{LayoutLMv2 (ACL 2021) \cite{ref30_xu2021_layoutlmv2}} &
\textbf{LayoutLMv3 (ACM MM 2022) \cite{ref31_huang2022_layoutlmv3}} \\
\hline

Text Encoder Init 
& BERT-base / RoBERTa 
& UniLMv2 
& RoBERTa \\
\hline

Visual Backbone 
& Faster R-CNN (fine-tune only) 
& ResNeXt-FPN (pre-training) 
& Linear patch projection (ViT-style, 16$\times$16) \\
\hline

Layout Input 
& 2D bbox embeddings (0--1000) 
& 2D bbox + spatial-aware attention biases 
& 2D bbox + segment-level layout \\
\hline

Pre-training Tasks 
& MVLM, MDC (optional) 
& MVLM, TIA, TIM 
& MLM, MIM, WPA \\
\hline

Image in Pre-training? 
& No 
& Yes 
& Yes \\
\hline

OCR Required? 
& Yes 
& Yes 
& Yes \\
\hline

FUNSD F1 
& 77.89 (LARGE) 
& 84.20 (LARGE) 
& 92.08 (LARGE) \\
\hline

RVL-CDIP Accuracy 
& 94.42\% (Base) 
& 95.25\% (Base) 
& 95.44\% (Base) \\
\hline

Key Advance 
& First layout-aware LM 
& Visual features integrated during pre-training 
& Unified text-image masking; CNN-free \\
\hline

\end{tabular}
\end{table}

\subsection{CLIP: Contrastive Vision–Language Alignment (OpenAI, 2021)}
While the LayoutLM family advanced document understanding within the OCR-dependent models, CLIP (Contrastive Language–Image Pre-training) \cite{ref32_radford2021_clip} demonstrated that images and text could be directly aligned in a shared embedding space through contrastive learning. CLIP uses a dual-encoder architecture that is an image encoder (either a modified ResNet or a Vision Transformer) and a text encoder (512-wide Transformer with masked self-attention) \cite{ref32_radford2021_clip}.Learned linear projections place the representations produced by both encoders in the same embedding space. The resulting vectors are L2-normalized before their similarity is calculated. In this sense, CLIP marked a fundamental conceptual shift for visual document retrieval. ColPali paper directly discusses how contrastive vision-language models map latent representations of text to corresponding visual representations through contrastive losses, citing CLIP \cite{ref32_radford2021_clip}. However, as ColPali also notes, CLIP's visual component was not specifically optimized for text understanding within documents, leaving a gap that document-specific models would need to fill. Furthermore, its single global vector architecture struggles to scale in retrieval accuracy, as the number of indexed images grows, it often fails to return the relevant image. Standard CLIP also fundamentally fails to process dense, visually rich documents, leaving a critical gap that other models would need to fill.

\subsection{Donut: OCR-Free Document Understanding Transformer (NAVER CLOVA, ECCV 2022)}
While CLIP proved vision-language alignment was feasible for natural images, Donut  \cite{ref13_kim2022_donut} is proposed as an OCR-free document understanding model. Donut uses a Transformer encoder-decoder: a Swin Transformer encoder to produce visual embeddings and a BART (Bidirectional and Auto-Regressive Transformer) decoder to generate token sequences conditioned on the visual features. For pre-training, the paper states the model is trained to read texts in reading order “from top-left to bottom-right, basically,” using next-token prediction. Donut achieved competitive accuracy on RVL-CDIP (Ryerson Vision Lab Complex Document Information Processing) document classification without any OCR, achieving results comparable to OCR-dependent models like LayoutLMv2. It excelled particularly on handwritten documents where OCR typically fails and demonstrated substantially faster inference by eliminating the entire OCR preprocessing pipeline. Critically, Donut validated the core thesis that end-to-end visual processing can match OCR-dependent pipelines on structurally diverse documents, as the authors state it is the first end-to-end trainable OCR-free Transformer method for document understanding.
\subsection{Flamingo: Few-Shot Multimodal Reasoning with Frozen Backbones (DeepMind, 2022)}
Flamingo \cite{ref33_alayrac2022_flamingo}, developed by Google’s DeepMind, established an efficient method for bridging frozen pre-trained vision and language models. It combined large language models with pre-trained vision encoders by using a Perceiver Resampler and interleaved cross-attention layers to inject visual information into the text generation process. The architecture connects three components. A frozen NFNet-F6 \cite{brock2021nfnets} vision encoder (pre-trained with a contrastive objective) produces spatial visual features from images. A Perceiver Resampler maps these variable-length visual features to a fixed set of 64 visual tokens using learned latent query vectors in a Transformer-based cross-attention module \cite{ref33_alayrac2022_flamingo}. These visual tokens are then injected into a frozen language model through gated cross-attention dense layers interleaved between the frozen LM layers \cite{ref33_alayrac2022_flamingo}. For visual document retrieval, Flamingo's architectural contribution was the demonstration that frozen pre-trained vision and language backbones could be efficiently connected through lightweight trainable adapters, preserving both models' knowledge while enabling multimodal reasoning \cite{ref33_alayrac2022_flamingo}. This frozen-backbone-plus-adapter framework directly influenced models like ColPali to produce document page embeddings for retrieval.
\subsection{Retrieval-Augmented Generation (RAG): Text-Centric Assumptions and Document Pipeline Constraints}
Retrieval-Augmented Generation (RAG) \cite{ref27_lewis2020_rag} was originally proposed in NLP as a general-purpose recipe for combining parametric memory (a pre-trained seq2seq generator) with non-parametric memory (a retrievable external index) to improve factuality, provenance, and updatability. The traditional RAG \cite{ref27_lewis2020_rag} assumes the retriever indexes text passages. For visually rich PDFs (tables, charts, multi-column layouts), converting the “page as authored” into clean passages typically requires an ingestion pipeline. ColPali highlights that document retrieval systems “mainly rely on the textual information they extract from document pages to index documents, often through lengthy and brittle processes,” which limits document retrieval applications such as RAG. Offline indexing is largely bottlenecked by preprocessing. Extracting usable text and structure from raw documents through layout detection, OCR, and chunking accounts for most of the processing time per page, and adding steps like captioning only makes this worse. Multi-stage pipelines pay this cost at every step in the chain, while visual document retrievers sidestep it by operating directly on the document image.
\subsection{Conclusion}
Section~\ref{sec:background} traced a clear trajectory for document retrieval from text-only embeddings and retrievers toward multimodal representations that can preserve the original appearance of documents, motivated by the limitations of OCR-heavy, text-first pipelines. As these architectures have matured, the bottleneck has shifted away from the embedding model itself and toward the data ingestion pipeline.
\par
Two complementary research responses emerge from the background:
\begin{enumerate}
\item Retrieval in vision space (direct page embedding): ColPali motivates “doing document retrieval by directly embedding the images of the document pages” and introduces a VLM (Vision Language Model) that produces multi-vector embeddings combined with late interaction for fast matching.
\item Screenshot-as-document unification: DSE \cite{ref3_ma2024_dse} proposes document screenshot embedding to avoid “tailored document parsing techniques and content extraction modules,” arguing these are “tedious, prone to errors, and [incur] information loss,” and proposes screenshots as a unified input that “does not require any content extraction preprocess” while preserving text, images, and layout.
\end{enumerate}
A third direction generalizes these ideas into universal multimodal embedders. jina-embeddings-v4 explicitly targets multimodal retrieval by unifying text and image representations in one model and supporting both single-vector and multi-vector embeddings. Building on these foundations, Section~\ref{sec:core_arch} will focus on three architecture families that define the current scope of visual document retrieval:
\begin{itemize} 
\item ColPali-style late-interaction VDR: multi-vector page embeddings with late interaction matching to reduce ingestion complexity while retaining fine-grained matching.
\item DSE-style screenshot embedding VDR: single-vector (bi-encoder) retrieval over rendered pages/screenshots that bypasses parsing and OCR.
\item jina-embeddings-v4-style universal multimodal embeddings: Universal multimodal embeddings in the style of jina-embeddings-v4 use a unified model for text to text and or image retrieval, including the retrieval of visually rich documents.
\end{itemize}

\section{Core Architectures: From Multi-Vector Late Interaction to Unified Multimodal Embeddings}\label{sec:core_arch}
The previous section traced the evolution from OCR-dependent pipelines to models capable of understanding images, which forms the foundation of OCR-free visual document retrieval. Building on that foundation, we will discuss the three main architectures driving modern OCR-free visual document retrieval. These architectures differ fundamentally in how they represent a document page within an embedding space. The same design choice ends up dictating almost everything else, from storage requirements to overall retrieval quality and infrastructure needs.
\par
The first approach we discuss is multi-vector late interaction. Introduced in ColPali \cite{ref1_colpali}, this method keeps a separate embedding for each image patch and saves the actual query and document comparison for a highly detailed token-level matching phase. The second approach is dense single-vector embedding, introduced in Document Screenshot Embedding (DSE) \cite{ref3_ma2024_dse}. Here, the entire page is compressed into one dense vector, enabling the use of standard approximate nearest-neighbor (ANN) indexes without any modifications. Finally, the third approach is unified dual-mode retrieval, which bridges the gap between the first two. Introduced through jina-embeddings-v4 \cite{ref35_jina_embeddings_v4}, this architecture can output both single-vector and multi-vector representations from the same model, depending on the specific task and requirements.
\par
In the following subsections, we will break down each architecture, explore its key variations, and summarize their similarities and differences in comparative tables. Please note that we are focusing purely on architecture, training, and infrastructure design in this section, and actual benchmark evaluations and performance results are saved for Section~\ref{sec2}. To maintain clarity and focus within this chapter, we have intentionally limited our discussion of open-source and derivative models. While a vast array of derivative models, various Vision Language Models (VLMs), and embeddings exist, we have prioritized the most widely adopted derivatives. Specifically, our selection highlights the state-of-the-art models currently featured on Hugging Face \cite{ref36_hf_visual_document_retrieval_models} and the top performers on the MTEB (Massive Text Embedding Benchmark) leaderboard for visual document retrieval \cite{ref37_mteb_leaderboard}.

\subsection{ColPali: Multi-Vector Late Interaction for Visual Document Retrieval}
ColPali \cite{ref1_colpali} approaches document retrieval as a vision language task using multi-vector matching. The main insight relies on the fact that vision language models already understand document pages by reading text, interpreting tables, and parsing charts. This allows developers to bypass OCR entirely and repurpose the internal representations of the models for retrieval. Instead of extracting and embedding text from a PDF, ColPali processes the raw page image through a VLM to generate patch-level embeddings for the document representation. According to the ColPali paper, a highly efficient document retrieval framework must deliver:
\begin{enumerate}[label=(\alph*)]
    \item strong retrieval performance
    \item fast online querying
    \item high-throughput corpus indexing
\end{enumerate}
 Traditional OCR-based methods fall short. They lose visual details, which compromises “strong retrieval performance”, and their indexing time exceeds 7 seconds per page, completely failing “high-throughput corpus indexing”. The ColPali successfully improves on all three fronts.

\subsubsection{Architecture}
\begin{figure}[h!]
    \centering
    \includegraphics[width=1.0\textwidth]{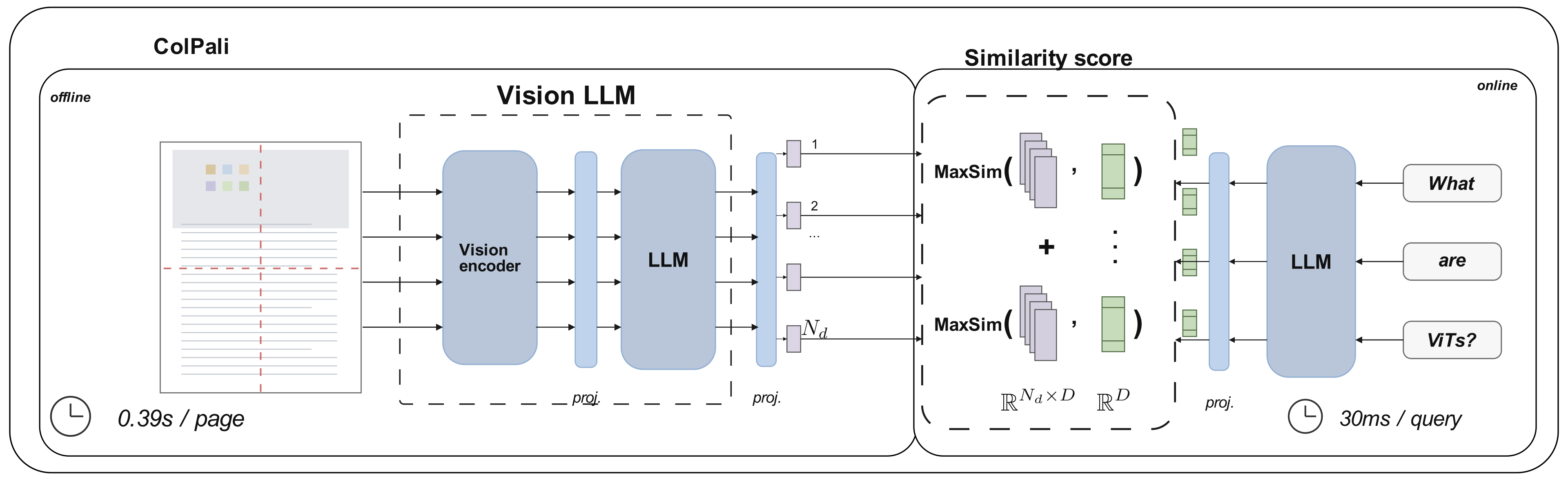}
    \caption{ ColPali Architecture as adapted from \cite{ref1_colpali}
    \label{fig:fig_2_colpali_arc}}
\end{figure}

The ColPali architecture has three components working together, as illustrated in Figure~\ref{fig:fig_2_colpali_arc}.

\begin{enumerate}[label=(\alph*)]
\item Vision Encoder (SigLIP-So400m/14 inside PaliGemma):
ColPali uses the vision encoder from PaliGemma-3B \cite{ref38_paligemma}, which builds upon the SigLIP-So400m/14 architecture \cite{ref39_siglip_so400m_patch14_384}. In the configuration employed by ColPali, the vision encoder generates “1,024 image patches/tokens per page”. The authors explicitly note this differs from the standalone SigLIP model, which produces only 729 patches \cite{ref40_sigmoid_loss_lip}. SigLIP is characterized by a pairwise sigmoid loss for image -text pretraining, in contrast to softmax-normalized contrastive objectives in CLIP-style training.
\item Language Model Contextualization (Gemma-2B via PaliGemma-3B):
The patch embeddings from SigLIP are projected into the Gemma-2B language model through PaliGemma-3B's “multimodal linear projection layer”. In PaliGemma’s Prefix-Language Model (Prefix-LM) architecture, attention is unrestricted across the image tokens and the user-provided input prefix. The model generates its output autoregressively. This contextualization step represents a critical architectural innovation. Each patch embedding is enriched with information from all other patches through the full-block attention mechanism of the LLM. For instance, a patch depicting a table header becomes aware of its broader context within a table rather than remaining an isolated text fragment. The LLM then maps visual patches into a latent space naturally aligned with textual representations because Gemma-2B underwent extensive pretraining on text.
\item Projection to Embedding Space:
\par
A linear projection layer maps each output token embedding from the LLM into a vector space with a reduced dimension of $D=128$, mirroring the approach used in the ColBERT embeddings \cite{ref1_colpali} \cite{ref41_colbert}. This applies equally whether the token originates from image patches or text inputs. The result is a multi-vector document representation comprising the 1,024 image patch embeddings alongside a small number of prompt tokens, each of dimension 128. ColPali paper reports a per-page embedding size of 257.5 KB at float16 precision.
\end{enumerate}
\subsubsection{Late Interaction Scoring (MaxSim)}
ColPali adopts ColBERT's late interaction mechanism for relevance scoring between the query and the document \cite{ref41_colbert}. Given a query $q$ with multi-vector representation $E_q \in \mathbb{R}^{N_q \times D}$ and a document $d$ with multi-vector representation $E_d \in \mathbb{R}^{N_d \times D}$, the late interaction score is computed as:
\begin{equation}
\mathrm{LI}(q,d) =
\sum_{i=1}^{N_q}
\max_{j \in \{1,\dots,N_d\}}
\left\langle E_q^{(i)}, E_d^{(j)} \right\rangle .
\end{equation}
For each query token embedding, the model finds the single most similar document patch embedding using the max operation. It then sums these maximum similarities across all query token embeddings using the sum operation. This MaxSim operator preserves fine-grained spatial information that single-vector approaches compress away, while still allowing document embeddings to be computed and indexed offline. Once the documents are indexed, only the lightweight MaxSim computation is performed at query time.
Similar to ColBERT, ColPali appends five \texttt{\textless unused0\textgreater} tokens to queries as differentiable query augmentation tokens. These tokens serve as soft query expansion or re-weighting terms.

\subsubsection{Contrastive Loss}
The Late Interaction operation is fully differentiable, enabling backpropagation. The in-batch contrastive loss is defined as:
\begin{equation}
\mathcal{L} =
\frac{1}{b}
\sum_{k=1}^{b}
\log \left( 1 + \exp \left( s_k^{-} - s_k^{+} \right) \right)
\end{equation}
where $s_k^{+} = \operatorname{LI}(q_k,d_k)$ is the positive score and
$s_k^{-} = \max_{l \in \{1,\dots,b\},\, l \ne k} \operatorname{LI}(q_k,d_l)$
is the hardest in-batch negative score. The authors note this is reformulated using the numerically stable softplus function.

\subsubsection{Training}
ColPali underwent a highly efficient single-epoch training process. The dataset featured 118\,695 English queries and page pairs. This data was split between open academic datasets (63 \%) and synthetic queries generated by Claude‑3 Sonnet \cite{anthropic2024claude3} (37\%). The exclusively English dataset was chosen specifically to test zero‑shot generalization on other languages. Training was conducted for one epoch using LoRA adapters (Low-Rank Adaptation) \cite{lora} with $\alpha=32$ and $r=32$ on the language model’s transformer layers, plus the final projection layer, with a paged AdamW 8-bit optimizer. The total batch size was 32 across an 8‑GPU setup with data parallelism, using a learning rate of $5\times10^{-5}$ with linear decay and 2.5\% warmup. The vision encoder was kept completely frozen, as unfreezing it caused a slight performance drop of -0.7 nDCG@5.

\subsubsection{Interpretability}
A notable result of the late interaction mechanism is its inherent interpretability. By superimposing MaxSim activation heatmaps over the original document image, one can precisely localize which page regions contribute most strongly to a given query term. The ColPali authors provide illustrative examples of this property. When queried with the token “hour", the model activates both text containing “hourly" and the x-axis of time-series charts, indicating that the model has acquired genuine visual understanding that extends beyond surface-level text matching. In a second example, the token “Kazakhstan" activates not only the word itself but also “Kashagan," an offshore oil field located in Kazakhstan. This behavior suggests that geographic and encyclopedic knowledge is successfully encoded within the patch-level representations, rather than being derived from lexical overlap alone.

\subsubsection{Indexing Efficiency}
Beyond retrieval quality, ColPali offers a substantially simpler and faster indexing pipeline relative to traditional approaches. The reported Unstructured-based pipeline takes 7.22 seconds to process each page. Its four stages run sequentially: layout detection takes 0.81 seconds, OCR takes 2.67 seconds, captioning takes 3.71 seconds, and page encoding takes 0.03 seconds. ColPali reduces this entire process to a single page encoding step at 0.39 seconds per page, representing an approximately 18-fold reduction in indexing time. The primary trade-off is storage overhead. Multi-vector representations at float16 precision require 257.5 KB per page, a footprint considerably larger than the 8.60 KB required by BGE-M3 \cite{m3embedding} or the 3.00 KB required by BM25 dense embeddings. Practical guidance on indexing and serving ColPali embeddings has been documented by several vector database providers, including Qdrant \cite{ref42_qdrant_colpali_blog}, Vespa \cite{ref43_vespa_colpali_blog}, Milvus \cite{ref45_milvus_colpali_docs}, Weaviate \cite{ref46_weaviate_multi_vector_embeddings}, Elastic \cite{ref47_elastic_colpali_part1}, and Zilliz \cite{ref44_zilliz_colpali_milvus_blog}.

\subsubsection{Derivatives of ColPali}
ColPali's architecture proved highly extensible. Within months, the original team (ILLUIN Technology) and third-party groups released improved variants that retained the core ColBERT-style late interaction mechanism while upgrading the VLM backbone, resolution handling, or model size. We summarize three notable derivative models below, with the summary presented in Table~\ref{tab:colpali_derivatives_comparison}:
\begin{enumerate}[label=(\alph*)]
    \item ColQwen2 \par
ColQwen2 \cite{ref48_vidore_colqwen2_v0_1} replaces PaliGemma with Qwen2-VL-2B-Instruct \cite{ref49_qwen2_technical_report} as the VLM backbone. The most significant architectural change involves “dynamic resolution handling”. While ColPali resized all images to a fixed resolution, which distorted aspect ratios and lost fine detail, ColQwen2 accepts images at their native resolution and aspect ratio. This process is capped at 768 image patches. ColQwen2 with 768 patches achieves an 86.6 nDCG@5 average across ViDoRe tasks compared to 81.3 for ColPali.
    \item ColSmol \par
ColSmol \cite{ref50_vidore_colsmol_256m} applies the ColPali design to the tiny SmolVLM \cite{ref51_smolvlm} models from HuggingFace. This produces visual document retrievers at 256M and 500M parameters, both of which generate 128-dimensional multi-vector embeddings. ColSmol targets resource-constrained deployment environments such as mobile devices, consumer laptops, and browser-based applications \cite{ref52_hf_cookbook_smol_multimodal_rag}. However, ViDoRe V2 \cite{ref16_mace2025_vidore_v2} results demonstrate a representational capacity threshold. Sub-1B models tend to lag on unseen data distributions.
    \item Nemotron ColEmbed V2 \par
Nemotron ColEmbed V2 \cite{ref53_nemotron_colembed_v2} from NVIDIA represents a family of three late-interaction models at 3B, 4B, and 8B parameters. The 3B variant, known as llama-nemotron-colembed-vl-3b-v2, is based on NVIDIA’s Eagle 2 \cite{ref54_eagle2}. It uses SigLIP-2 as the image encoder and Llama 3.2 3B as the LLM backbone \cite{ref53_nemotron_colembed_v2}. The 4B and 8B variants utilize Qwen3-VL backbones alongside SigLIP-2 vision encoders and MLP-based vision-language mergers \cite{ref53_nemotron_colembed_v2}. Nemotron ColEmbed V2 introduces several key innovations. First, it features bidirectional attention by converting the unidirectional attention of the causal decoder to full bidirectional attention for encoding. This adjustment substantially improves retrieval accuracy. Second, it employs hard-negative mining with cluster-based sampling. Third, it utilizes model merging through the weighted averaging of four to eight individually trained models. This technique yields accuracy gains of 0.8 to 1.5 percent that scale with model size. The 8B model currently leads the ViDoRe V3 leaderboard as of February 2026 with a score of 63.42 nDCG@10.
\end{enumerate}
\begin{table}[htbp]
\centering
\caption{ColPali Derivatives Comparison}
\label{tab:colpali_derivatives_comparison}
\small
\begin{tabular}{|p{1.5cm}|p{2.5cm}|p{3.0cm}|p{3.0cm}|p{3.5cm}|}
\hline
\textbf{Feature} & 
\textbf{ColPali \cite{ref1_colpali}} & 
\textbf{ColQwen2 \cite{ref48_vidore_colqwen2_v0_1}} & 
\textbf{ColSmol (256M/500M) \cite{ref50_vidore_colsmol_256m}} & 
\textbf{Nemotron / ColEmbed V2 (8B) \cite{ref53_nemotron_colembed_v2}} \\
\hline

VLM Backbone 
& PaliGemma-3B (SigLIP + Gemma-2B) 
& Qwen2-VL-2B-Instruct 
& SmolVLM 
& Qwen3-VL-8B \\
\hline

Parameters 
& $\sim$3B 
& $\sim$2B 
& $\sim$256M / $\sim$500M 
& $\sim$8.14B \\
\hline

Vision Encoder 
& SigLIP-So400m/14 
& Qwen2-VL native 
& SigLIP-based 
& SigLIP-2 \\
\hline

Image Resolution 
& Fixed 
& Dynamic (native aspect ratio) 
& Dynamic (tile-based) 
& Dynamic (native resolution) \\
\hline

Patches per Page 
& 1,024 (fixed) 
& $\leq$768 (configurable) 
& Variable 
& Variable (max\_input\_tiles configurable) \\
\hline

Embedding Dim 
& 128 
& 128 
& 128 
& 4,096 (8B) / 2,560 (4B) / 3,072 (3B) \\
\hline

Attention Type 
& Full over image/prefix tokens (Prefix-LM) 
& Causal 
& Causal 
& Bidirectional (modified from causal) \\
\hline

Training Data 
& 118,695 pairs (English) 
& Extended from ColPali 
& ColPali-style 
& Multi-stage with cluster-based sampling \\
\hline

Key Innovation 
& Original late-interaction VDR approach 
& Dynamic resolution + stronger VL backbone 
& Ultra-compact for edge deployment 
& Bidirectional attention + model merging \\
\hline

License 
& Gemma 
& Apache 2.0 + MIT 
& Apache 2.0 + MIT 
& CC BY-NC 4.0 \\
\hline

\end{tabular}
\end{table}

\subsection{Document Screenshot Embedding (DSE): Dense Single-Vector Retrieval}

While ColPali demonstrated the power of multi-vector representations for visual document retrieval, the multi-vector approach introduces a significant infrastructure burden. Storing and searching across thousands of vectors per page requires specialized multi-vector indexes and MaxSim-capable engines. Document Screenshot Embedding (DSE), introduced by Ma, Lin et. al. \cite{ref3_ma2024_dse}, takes a fundamentally different architectural bet. It compresses the entire document page screenshot into a single dense vector, which allows standard ANN indexes to scale without special multi-vector operators.
The DSE paper identifies two underlying issues with existing retrieval methods. First, preprocessing is non-trivial because specialized processing is required to handle various document types and content modalities. Second, content extraction breaks the original appearance of the document, which disrupts its visual context and layout integrity. DSE proposes screenshots as a unified input format that preserves all information, including text, images, and layout, in any document while remaining trivially easy to obtain.

\subsubsection{Architecture}
\begin{figure}[h!]
    \centering
    \includegraphics[width=1.0\textwidth]{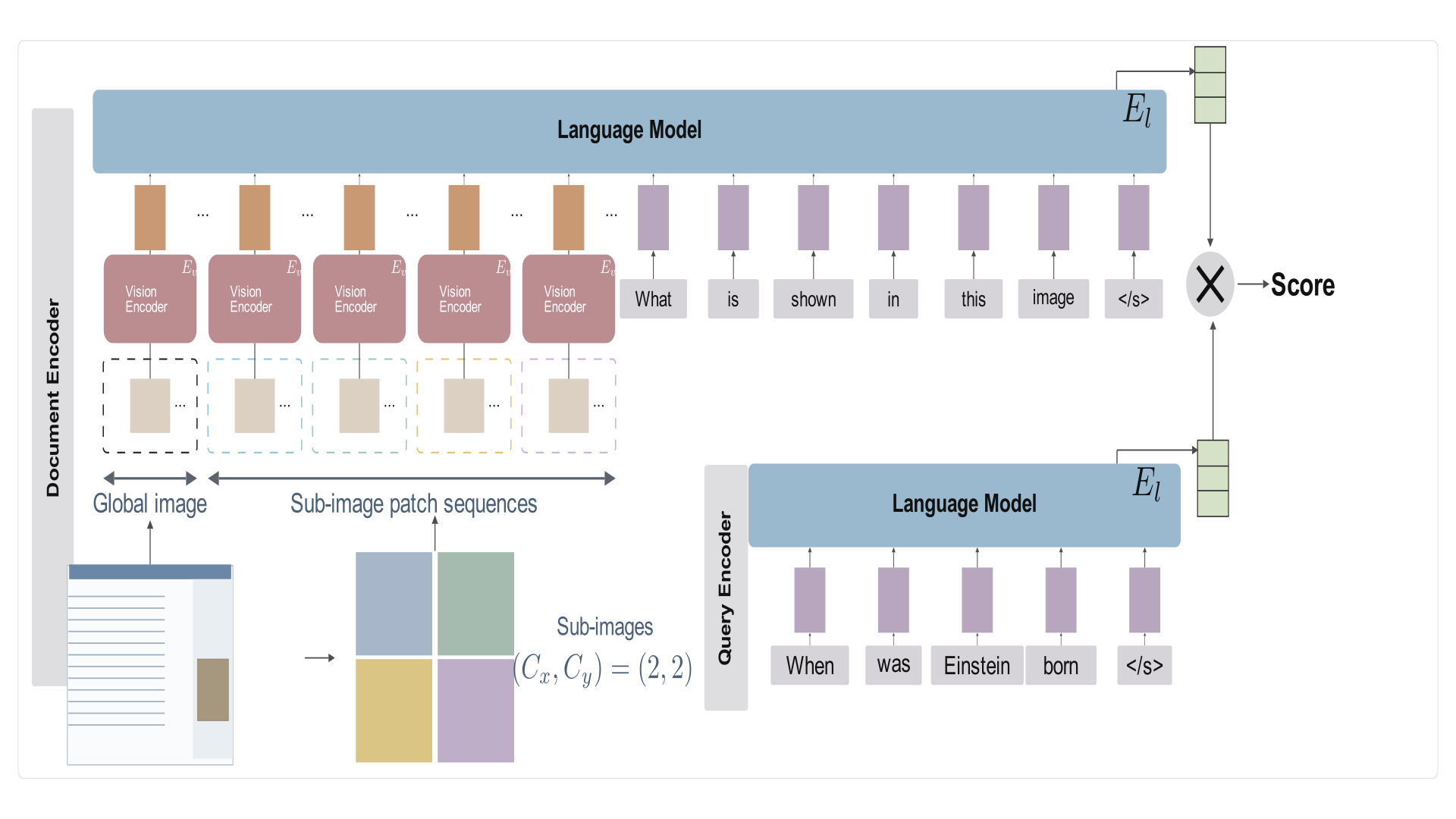}
    \caption{The Architecture of Document Screenshot Embedding (DSE), as adapted from \cite{ref3_ma2024_dse} }
    \label{fig:fig_3_dsc_arch}
\end{figure}

DSE adopts a “bi-encoder architecture" for dense retrieval as illustrated in Figure~\ref{fig:fig_3_dsc_arch}. A document screenshot and a text query are encoded into dense vectors using separate encoding pathways that share the same underlying language model.
When a document screenshot $D$ is provided, it is first processed by a vision encoder $E_v$ (CLIP-ViT-Large-Patch14-336 \cite{ref55_openai_clip_vit_large_patch14_336} in the original configuration). The screenshot is first resized to \(336 \times 336\) pixels and then split into \(24 \times 24\) patches, producing 576 patches in total, with each patch covering \(14 \times 14\) pixels. This patch count can be insufficient for preserving small textual details in screenshots that contain dense text. DSE addresses this limitation by using a large vision-language model, specifically Phi-3-Vision in the original work, which can process the image at a finer granularity by dividing it into multiple cropped sub-images and representing them with a larger number of patches.

Given a screenshot divided into $C_x \times C_y$ sub-images, the embedding produces $(C_x \times C_y + 1) \times 576$ patch latent representations, and the “+1" accounts for an additional global thumbnail of the full page. Every four patch representations are concatenated and projected into one embedding for the language model, yielding $(C_x \times C_y + 1) \times 576/4$ input embeddings.
\par
These patch embeddings are concatenated with a text prompt and fed to the language model. To aggregate the sequence into a single vector, DSE uses the embedding of the end-of-sequence token \texttt{</s>} from the last hidden state:
\begin{equation}
V_d = E_l\!\left(E_v(D), \text{prompt}\right)[-1]
\end{equation}
\textbf{Query Tower (Text-only):} Queries are text-only and directly input to the same language model using the template \texttt{<s>query</s>}, with the last hidden state of \texttt{</s>} used as the query embedding:
\begin{equation}
V_q = E_l(Q)[-1]
\end{equation}
\textbf{Cosine Similarity:} The similarity between a query and a document is computed as:
\begin{equation}
\mathrm{Sim}(Q, D) =
\frac{V_q^{\top} V_d}{\lVert V_q \rVert \, \lVert V_d \rVert}
\end{equation}
\textbf{InfoNCE Contrastive Loss \cite{ref56_infonce_emergent_mind}:} During training, the embedding model is optimized using the InfoNCE Contrastive Loss:
\begin{equation}
L(Q, D^{+}, D_N) =
- \log
\frac{
\exp\!\left( \mathrm{Sim}(Q, D^{+}) / \tau \right)
}{
\sum_{D_i \in \{D^{+}\} \cup D_N}
\exp\!\left( \mathrm{Sim}(Q, D_i) / \tau \right)
}
\end{equation}
where $D^+$ denotes the positive document, $D_N$ the set of negative documents (including hard negatives and in-batch negatives), and $\tau$=0.02 is the temperature parameter.

\subsubsection{The Efficiency and Granularity Trade-off}
A key design axis in DSE is the number of sub-image crops. As the number of crops increases from (1,1) to (4,4), top-10 retrieval accuracy on the Wiki-SS NQ benchmark increases from 62.0\% to 73.7\%, but document encoding speed decreases from 12.2 documents/second to 4.3 documents/second on a single H100 GPU. The DSE authors recommend $(C_x, C_y) = (2, 2)$ or $(3, 3)$ as a reasonable trade-off between performance and computational cost.

\subsubsection{Training}
For training, Document Screenshot Embedding uses Low-Rank Adaptation (LoRA) with a rank of $r$ = 8, a scaling factor of $\alpha$ = 64, and a dropout rate of 0.1, applied to all projection layers within the model. Representations are pooled at the end-of-sequence (EOS) token, and contrastive learning is carried out with a temperature of $\tau$ = 0.02, using “one hard negative” per query. The entire training process spans a single epoch with a cumulative batch size of 128, distributed across two NVIDIA A100 GPUs, each equipped with 80 GB of memory.
Certain attention heads in Document Screenshot Embedding exhibit global behavior, directing their focus toward high-level structural elements such as embedded images, logos, titles, and section boundaries. In contrast, other heads operate at a much finer scale, concentrating on individual characters, specific keywords, and localized textual features. This observed separation between global and local attention heads provides evidence that Document Screenshot Embedding is capable of encoding document information at multiple levels of granularity.

\subsubsection{Derivative models of Document Screenshot Embedding}
This section explores two Document Screenshot Embedding model derivatives, which include “dse-qwen2-2b-mrl-v1" and “vdr-2b-multi-v1".

\textbf{3.2.4.1 Derivative: “dse-qwen2-2b-mrl-v1"}
The dse-qwen2-2b-mrl-v1 model \cite{ref57_mrlight_dse_qwen2_2b_mrl_v1} \cite{ref58_dataloop_mrlight_dse_qwen2_2b_mrl_v1} represents the evolution of the DSE approach from Phi-3-vision to the Qwen2-VL-2B \cite{ref49_qwen2_technical_report} backbone. It retains the core DSE bi-encoder architecture. This specific architecture encodes document screenshots into dense single vectors via the last hidden state of the end-of-sequence token. However, it upgrades the VLM to Qwen2-VL \cite{ref49_qwen2_technical_report}. This upgrade offers stronger vision capabilities alongside multilingual text understanding. The model introduces several key improvements:
\begin{enumerate}[label=(\alph*)]
\item First, it utilizes Matryoshka Representation Learning (MRL) \cite{ref59_matryoshka_representation_learning}. This technique trains the model to produce embeddings where dimensions are ordered by semantic significance. This mathematical ordering allows developers to truncate the full embedding dimension down to smaller sizes while successfully retaining retrieval quality.
\item Second, it features flexible input image resolution. Users can easily adjust the resized height and resized width parameters to fit specific GPU memory constraints.
\item Third, it incorporates warm-up pretraining on MS MARCO passage data via Tevatron/msmarco-passage-aug. This pretraining phase enables the model to encode documents as text input effectively.
\end{enumerate}
Ultimately, the model achieves a strong 85.8 nDCG@5 on the ViDoRe V1 leaderboard.
\par
\textbf{3.2.4.2 Derivative: “vdr-2b-multi-v1"}
The vdr-2b-multi-v1 model builds directly upon dse-qwen2-2b-mrl-v1 \cite{ref60_llamaindex_vdr_2b_multi_v1} \cite{ref61_hf_blog_vdr_2b_multilingual}. The authors constructed a custom dataset of 500,000 query and image pairs covering five languages, namely Italian, Spanish, English, French, and German. For a given language, topic-based search queries are generated and used alongside language filters to scrape PDFs from the web. Each page from these documents is then fed into a document layout analysis model that assigns it a label that is text-only, visual-only, or mixed. The authors then carefully sample from these labeled pages so that all three types are equally represented in the final training set. This final step is important because, without it, the dataset would likely skew heavily toward text-only pages, which are far more common in most PDF data.
\par
The vdr-2b-multi-v1 visual document retrieval model generates single-vector embeddings of 1,536 dimensions and supports Matryoshka Representation Learning. In practice, this means the embeddings can be truncated to a smaller set of pre-trained dimensions (1536, 1024, 768, 512, 384, or 256) without significant loss in retrieval quality. According to the authors, even at reduced dimensionality, the model retains between 98 and 99 percent of its original performance. This flexibility is useful in deployment scenarios where memory or latency constraints make storing full-sized vectors impractical. Binary quantization to 1,536 bit vectors retains approximately 97 percent quality. The practical storage implication is dramatic. It requires approximately 6 KB per page at float32 or about 3 KB at float16 for a single vector. This is vastly smaller than the 257.5 KB per page required by the ColPali multiple vector representation. The model works with any standard vector database, such as FAISS \cite{douze2024faiss}, Qdrant \cite{ockerman2025qdrant}, Milvus \cite{wang2021milvus}, and Pinecone \cite{ingber2025pinecone}, without requiring specialized multiple vector infrastructure. It allocates approximately 4.4 GB of VRAM when loaded. Furthermore, it can run inference with a batch size of 16 and 768 image patches even on an inexpensive NVIDIA T4 GPU. The summary of comparison for Document Screenshot Embedding and its derivatives is present in Table~\ref{tab:dse_family_comparison}.
\begin{table}[htbp]
\centering
\caption{Document Screenshot Embedding Family Comparison}
\label{tab:dse_family_comparison}
\small
\begin{tabular}{|p{2.2cm}|p{3.5cm}|p{3.0cm}|p{3.5cm}|}
\hline
\textbf{Feature} & 
\textbf{Document Screenshot Embedding (Phi-3-vision) \cite{ref3_ma2024_dse}} & 
\textbf{dse-qwen2-2b-mrl-v1 \cite{ref58_dataloop_mrlight_dse_qwen2_2b_mrl_v1}} & 
\textbf{vdr-2b-multi-v1 \cite{ref60_llamaindex_vdr_2b_multi_v1}} \\
\hline

VLM Backbone 
& Phi-3-vision 
& Qwen2-VL-2B 
& Qwen2-VL-2B (fine-tuned from dse-qwen2-2b-mrl-v1) \\
\hline

Parameters 
& $\sim$4B 
& $\sim$2B 
& $\sim$2B \\
\hline

Embedding Type 
& Single dense vector 
& Single dense vector 
& Single dense vector \\
\hline

Embedding Dim 
& Hidden state size of Phi-3-vision 
& Flexible (MRL-enabled) 
& 1,536 (truncatable: 1024, 768, 512, 384, 256) \\
\hline

Matryoshka (MRL) 
& No 
& Yes 
& Yes \\
\hline

Languages 
& English 
& English and French (with MS MARCO warm-up) 
& Italian, Spanish, English, French, German \\
\hline

Training Data 
& Wiki-SS (NQ questions) 
& Docmatix-IR + MS MARCO 
& 500K multilingual query-image pairs \\
\hline

Cross-lingual Retrieval 
& Not evaluated 
& Limited 
& Yes (e.g., Italian queries to German documents) \\
\hline

Binary Quantization 
& Not evaluated 
& Supported 
& $\sim$97\% quality at 10x compression \\
\hline

ViDoRe V1 nDCG@5 
& N/A (different benchmark) 
& 85.8 
& 84.0 (at 768 tokens) \\
\hline

Key Innovation 
& Defined the screenshot-to-single-vector approach 
& MRL + Qwen2-VL backbone 
& Multilingual training + cross-lingual retrieval \\
\hline

\end{tabular}
\end{table}
\subsection{Jina-Embeddings-v4: Unified Dual-Mode Multimodal Retrieval}
ColPali and Document Screenshot Embedding as vision retrieval models, each brings its own set of strengths and trade-offs. The multi-vector late interaction mechanism in ColPali tends to perform better when queries require fine-grained matching against tables, charts, or spatially complex layouts, since token-level similarity scores can capture positional relationships that a single vector would compress away. On the other hand, single-vector dense retrieval as used in Document Screenshot Embedding is far easier to deploy. Storage costs are lower, indexing is more straightforward. Neither approach strictly dominates the other, and real-world production pipelines often end up needing both or might end up using one, depending on the types of documents and queries they handle. They utilize dense vectors for fast candidate generation over large corpora and multi-vector representations for high-precision re-ranking on the final shortlist. The jina-embeddings-v4 \cite{ref35_jina_embeddings_v4} was designed as a response to this. This 3.8-billion-parameter multimodal embedding model is unique in offering both single-vector and multi-vector outputs within the same model. A single model brings together its text and image representations, while text, images, and document screenshots follow a common processing pathway. The Jina AI team’s aim is to minimize or eliminate the modality gap by mapping every input modality to a common semantic space.

\subsubsection{Architecture}
\begin{figure}[h!]
    \centering
    \includegraphics[width=1.0\textwidth]{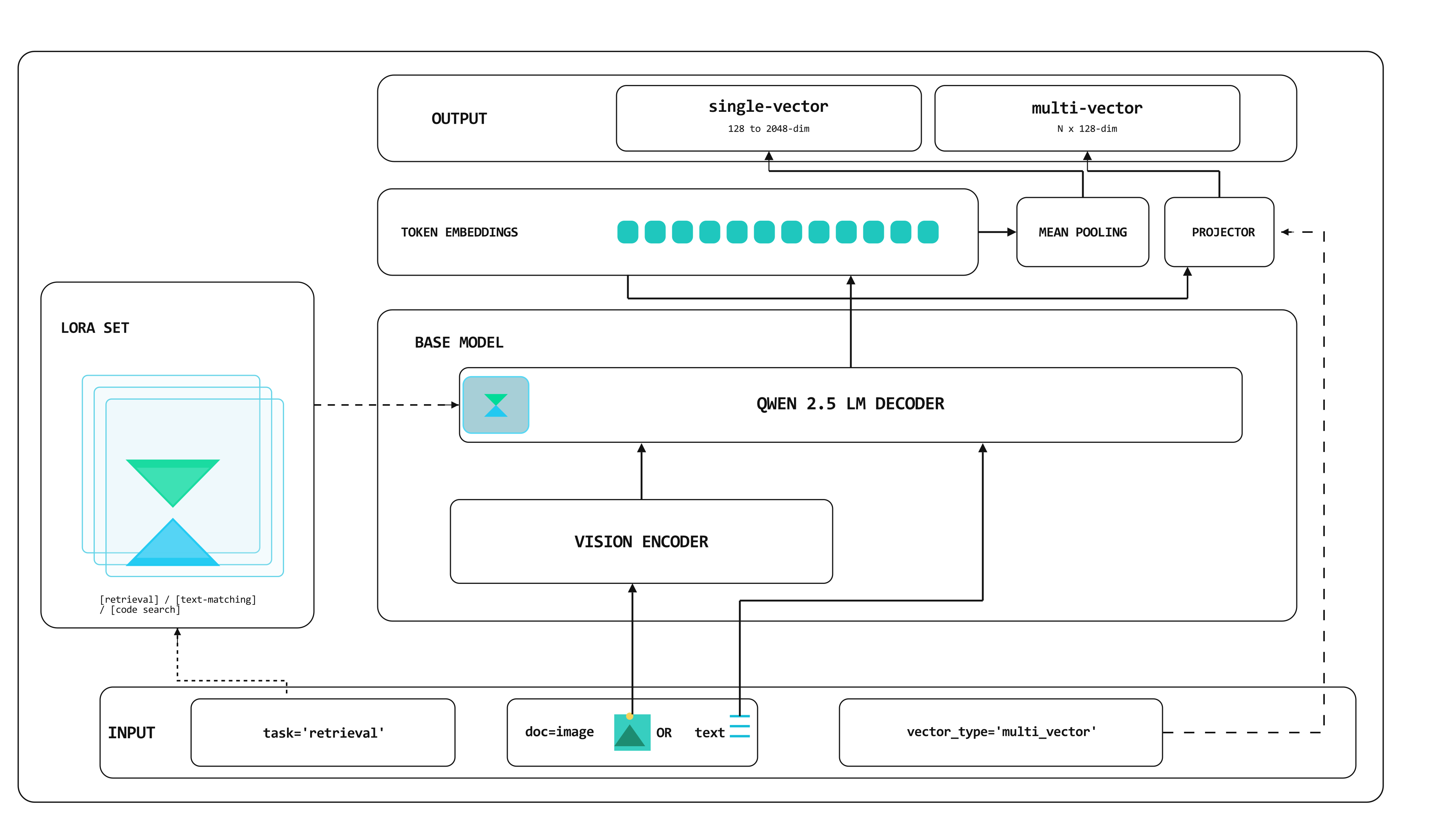}
    \caption{The architecture of jina-embeddings-v4 as adapted from \cite{ref35_jina_embeddings_v4}}
    \label{fig:fig_4_jina_embeddding_arc}
\end{figure}

The architecture of jina-embeddings-v4 is built on the Qwen2.5-VL-3B-Instruct as shown in Figure~\ref{fig:fig_4_jina_embeddding_arc}.

Unlike CLIP-style dual-encoder models that process text and images through separate encoders, jina-embeddings-v4 uses a single processing path. The image first passes through a vision encoder, which represents its visual content as a sequence of tokens. The language model decoder then receives these visual tokens together with the text tokens and applies contextual attention across the combined input. In this architecture, the image embedding component functions as a preprocessing stage for the LLM, transforming the image into vectorized “image tokens" that can be handled together with textual input. Processing both modalities within the same model helps eliminate the modality gap commonly associated with dual-encoder architectures. A key architectural innovation is the support for two output modes that can be selected at inference time:
\begin{enumerate}[label=(\alph*)]
\item Single-vector embeddings
For single-vector representations, mean pooling is performed over the base model’s final hidden layer, yielding a dense embedding with 2048 dimensions. The model uses Matryoshka Representation Learning (MRL), which organizes information across the embedding dimensions so that the representation can be shortened when needed. As a result, the embedding can be reduced to as few as 128 dimensions while retaining nearly the same level of precision.
\item Multi-vector embeddings
An additional projection layer maps each token output to 128-dimensional vectors. This produces $N \times 128$-dimensional embeddings, where $N$ represents the number of input tokens, including image tokens. This output is directly comparable to ColBERT and ColPali embeddings and is intended for late interaction scoring.
\end{enumerate}
The late interaction similarity for multi-vector output is computed as:
\begin{equation}
s_{\mathrm{late}}(q, p) =
\sum_{i=1}^{n}
\max_{j \in \{1, \dots, m\}}
q_i \cdot p_j^{\top}
\end{equation}
Following the design of jina-embeddings-v3 \cite{ref62_jina_embeddings_v3}, the model incorporates three task-specific LoRA adapters. Each adapter contains approximately 60M parameters, which represent less than 2 percent of the backbone.
\begin{itemize}
\item Retrieval adapter: “Asymmetric query–document embedding with hard negatives”.
\item Text-matching adapter: “Semantic similarity and symmetric retrieval using CoSENT loss \cite{ref63_cosent_taslp}”.
\item Code adapter: “Natural language-to-code retrieval and code similarity” \cite{ref35_jina_embeddings_v4}.
\end{itemize}
During training, both the backbone model and the multi-vector projection layer are kept fixed, while updates are applied only to the LoRA adapters. Users can select the appropriate adapter at inference time. All three options support both image and text encoding \cite{ref35_jina_embeddings_v4}.

\subsubsection{Training}
The training proceeds in two phases:
\par
\begin{enumerate}[label=(\alph*)]

\item In \textbf{Phase 1 (Pair Training):} The formal loss functions are defined to match both the single-vector and multi-vector objectives. Let \(B_{\mathrm{text}}\) denote the text-text pair batch and \(B_{\mathrm{img}}\) denote the text-image pair batch. The notation \(B_{\mathrm{img}}\) is used for the text-image batch so that it is not confused with the multi-vector objective. For any batch \(B\), \(S_{\mathrm{dense}}(B)\) is the similarity matrix computed from normalized single-vector embeddings, and \(S_{\mathrm{late}}(B)\) is the similarity matrix computed from normalized multi-vector embeddings using late interaction.

The late-interaction score is normalized during training as:
\begin{equation}
s'_{\mathrm{late}}(q_i,p_j)
=
\frac{s_{\mathrm{late}}(q_i,p_j)}{t},
\end{equation}
where \(t\) is the number of tokens in \(q_i\).

For a similarity matrix \(S(B)\), let \(s_{i,j}\) denote the score between the \(i\)-th query-side item and the \(j\)-th candidate-side item. The row-wise log-softmax score is:
\begin{equation}
\operatorname{softmax}(S,\tau,i,j)
=
\log
\frac{\exp(s_{i,j}/\tau)}
{\sum_{k=0}^{n}\exp(s_{i,k}/\tau)} .
\end{equation}

The contrastive InfoNCE objective selects the diagonal entry \((i,i)\), since \(q_i\) and \(p_i\) form the matched pair in the batch:
\begin{equation}
L_{\mathrm{NCE}}(S(B),\tau)
=
-
\sum_{i=0}^{n}
\operatorname{softmax}(S(B),\tau,i,i).
\end{equation}

The dense and late-interaction score distributions are aligned through:
\begin{equation}
L_D(B,\tau)
=
D_{\mathrm{KL}}
\left(
S'_{\mathrm{dense}}(B)
\,\|\, 
S'_{\mathrm{late}}(B)
\right),
\qquad
S'_{i,j}
=
\frac{\exp(s_{i,j}/\tau)}{\sum_{k=0}^{n}\exp(s_{i,k}/\tau)}.
\end{equation}

For the text-text pair batch, the single-vector component is:
\begin{equation}
L_{\mathrm{text}}^{\mathrm{single}}
=
w_1 L_{\mathrm{NCE}}
\left(S_{\mathrm{dense}}(B_{\mathrm{text}}),\tau\right).
\end{equation}

The text-text multi-vector component is:
\begin{equation}
L_{\mathrm{text}}^{\mathrm{multi}}
=
w_2 L_{\mathrm{NCE}}
\left(S_{\mathrm{late}}(B_{\mathrm{text}}),\tau\right).
\end{equation}

The text-text alignment component is:
\begin{equation}
L_{\mathrm{text}}^{\mathrm{align}}
=
w_3 L_D(B_{\mathrm{text}},\tau).
\end{equation}

Thus, the text-text batch loss is:
\begin{equation}
L_{\mathrm{text}}
=
L_{\mathrm{text}}^{\mathrm{single}}
+
L_{\mathrm{text}}^{\mathrm{multi}}
+
L_{\mathrm{text}}^{\mathrm{align}}.
\end{equation}

For the text-image pair batch, the single-vector component is:
\begin{equation}
L_{\mathrm{img}}^{\mathrm{single}}
=
w_4 L_{\mathrm{NCE}}
\left(S_{\mathrm{dense}}(B_{\mathrm{img}}),\tau\right).
\end{equation}

The text-image multi-vector component is:
\begin{equation}
L_{\mathrm{img}}^{\mathrm{multi}}
=
w_5 L_{\mathrm{NCE}}
\left(S_{\mathrm{late}}(B_{\mathrm{img}}),\tau\right).
\end{equation}

The text-image alignment component is:
\begin{equation}
L_{\mathrm{img}}^{\mathrm{align}}
=
w_6 L_D(B_{\mathrm{img}},\tau).
\end{equation}

Thus, the text-image batch loss is:
\begin{equation}
L_{\mathrm{img}}
=
L_{\mathrm{img}}^{\mathrm{single}}
+
L_{\mathrm{img}}^{\mathrm{multi}}
+
L_{\mathrm{img}}^{\mathrm{align}}.
\end{equation}

The final Phase 1 joint objective combines both batches and expands to:
\begin{equation}
\begin{split}
L_{\mathrm{joint}}(B_{\mathrm{text}},B_{\mathrm{img}},\tau)
&=
w_1 L_{\mathrm{NCE}}
\left(S_{\mathrm{dense}}(B_{\mathrm{text}}),\tau\right)
+
w_2 L_{\mathrm{NCE}}
\left(S_{\mathrm{late}}(B_{\mathrm{text}}),\tau\right)
+
w_3 L_D(B_{\mathrm{text}},\tau)
\\
&\quad+
w_4 L_{\mathrm{NCE}}
\left(S_{\mathrm{dense}}(B_{\mathrm{img}}),\tau\right)
+
w_5 L_{\mathrm{NCE}}
\left(S_{\mathrm{late}}(B_{\mathrm{img}}),\tau\right)
+
w_6 L_D(B_{\mathrm{img}},\tau).
\end{split}
\end{equation}

Here, \(w_1,\ldots,w_6\) are loss weights and \(\tau\) is the temperature parameter. Matryoshka loss is applied to the base loss in both phases so that the single-vector embeddings remain truncatable.
\item In \textbf{Phase 2 (Task-Specific Training):} The pair-trained adapter is duplicated to create three task-specific adapters, which are then individually trained. The retrieval adapter uses an extended contrastive InfoNCE loss function with hard negatives:
\begin{equation}
L_{\mathrm{NCE+}}(S(B), \tau) =
\sum_{r \in B}
\left[
- \ln
\frac{
e^{s(q,\, p) / \tau}
}{
\sum_{i=1}^{k} \left[ 
e^{s(q,\, p_i) / \tau} + 
\sum_{j=1}^{m} e^{s(q,\, n_{j,i}) / \tau} 
\right]
}
\right]
\end{equation}
where $r = (q, p, n_1, \ldots, n_m)$ is a tuple in batch $B$ of size $k$, $(q, p)$ is a query--positive pair, $p_i$ ($i = 1, \ldots, k$) are in-batch positives, and $n_{j,i}$ ($j = 1, \ldots, m$) are hard negatives.

The training data for multimodal pairs is notably eclectic that is, rather than relying solely on image-caption pairs, jina-embeddings-v4 was trained on website screenshots, rendered Markdown files, charts, tables, and materials “found in the wild" with queries consisting of questions, keywords, long descriptions, and factual statements.
\end{enumerate}

\subsubsection{The Jina-VDR Benchmark}
Jina AI developed “Jina-VDR” to broaden evaluation beyond ViDoRe’s English and French question-answering tasks on charts, tables, and PDF pages. The multilingual, multi-domain suite extends ViDoRe with “30 additional tasks”. Its queries include factual statements, descriptions, and questions, while its domains range from historical documents and legal texts to marketing materials. The material types include maps, manuals, printed text, tables, and charts. On this benchmark, jina-embeddings-v4’s multi-vector mode achieves an average nDCG@5 of 80.55, compared with 63.80 for ColPali-v1.2 and 67.25 for dse-qwen2-2b-mrl-v1. Vector database integrations are also available through Qdrant \cite{ref64_qdrant_docs_jina_embeddings} and Pinecone \cite{ref65_pinecone_docs_jina_embeddings_v4}.

\subsection{Comparative Analysis}
Having examined each architecture in detail, we now position them relative to one another and discuss architectural and practical differences.

\subsubsection{Common Foundations}
Despite their different output representations, all three architectures share several foundational design choices, as shown in Table~\ref{tab:common_properties_vlm_retrieval}:
\par

\begin{table}[htbp]
\centering
\caption{Commonalities Across All Three Approaches}
\label{tab:common_properties_vlm_retrieval}
\small
\begin{tabular}{|p{2.2cm}|p{11.0cm}|}
\hline
\textbf{Common Property} & 
\textbf{Description} \\
\hline

OCR-free design 
& All three process raw document page images (or screenshots) directly, bypassing OCR, layout detection, and chunking pipelines entirely. \\
\hline

VLM backbone 
& Each architecture is built on a pretrained vision-language model: ColPali on PaliGemma-3B, DSE on Phi-3-vision (or Qwen2-VL in derivatives), and jina-embeddings-v4 on Qwen2.5-VL-3B-Instruct. \\
\hline

Contrastive training 
& All three use contrastive objectives with in-batch and/or hard negatives. ColPali uses a softplus/logistic objective over hardest in-batch negatives, while DSE and jina-embeddings-v4 use InfoNCE-style losses. \\
\hline

Vision encoder to LM pipeline 
& In every case, a vision encoder tokenizes the image into patch embeddings, which are then processed by a language model to produce contextually enriched representations. \\
\hline

Query = text, Document = image 
& All three focus on the asymmetric retrieval setting: text queries against document page images (though jina-embeddings-v4 additionally supports image-to-image and text-to-text retrieval). \\
\hline

Page-level retrieval 
& The atomic unit of retrieval is a full document page (or screenshot), not a sub-page region or a text passage. \\
\hline

LoRA-based fine-tuning 
& All three use parameter-efficient fine-tuning (LoRA) rather than full model retraining, typically keeping vision encoders frozen or partially frozen. \\
\hline

\end{tabular}
\end{table}

\subsubsection{Architectural and Practical Differences}
We discuss the key differences in Table ~\ref{tab:technical_comparison_retrieval}.
\par
\begin{table}[htbp]
\centering
\caption{Technical Comparison of Retrieval Approaches}
\label{tab:technical_comparison_retrieval}
\small
\begin{tabular}{|p{2cm}|p{3.5cm}|p{4.3cm}|p{4.3cm}|}
\hline
\textbf{Dimension} & 
\textbf{ColPali (Multi-Vector Late Interaction) \cite{ref1_colpali}} & 
\textbf{DSE (Dense Single-Vector) \cite{ref3_ma2024_dse}} & 
\textbf{Jina-v4 (Unified Dual-Mode) \cite{ref35_jina_embeddings_v4}} \\
\hline

Representation type 
& Multi-vector ($\sim$1,024 patches $\times$ 128-d per page) 
& Single dense vector (dimension depends on backbone; e.g., 1,536-d in dse-qwen2-2b-mrl-v1) 
& Both: single-vector (2,048-d) and multi-vector ($N \times 128$-d) \\
\hline

Scoring mechanism 
& MaxSim late interaction 
& Cosine similarity 
& Cosine (single-vector) or MaxSim late interaction (multi-vector) \\
\hline

Storage per page (float16) 
& $\sim$257.5\,KB 
& $\sim$3\,KB for a 1,536-d float16 vector 
& $\sim$4\,KB (single-vector) or variable (multi-vector) \\
\hline

Vector DB requirements 
& Multi-vector indexes (Qdrant, Vespa, Milvus, Weaviate, Elastic) 
& Any standard ANN index (FAISS, Qdrant, Milvus, Pinecone) 
& Standard ANN (single-vector mode) or multi-vector index (multi-vector mode) \\
\hline

Fine-grained matching 
& Excellent (patch-level token interaction) 
& Limited (compressed into single vector) 
& Mode-dependent \\
\hline

Interpretability 
& Strong (MaxSim heatmaps) 
& Limited (attention visualization available) 
& Multi-vector mode can enable heatmaps \\
\hline

Matryoshka (MRL) 
& Not in original (Nemotron uses linear projections, not MRL) 
& Yes (dse-qwen2-2b-mrl-v1; vdr-2b) 
& Yes (single-vector truncatable 128 to 2,048) \\
\hline

Multilingual support 
& English training, zero-shot generalization 
& English (DSE); 5 languages (vdr-2b-multi-v1) 
& Multilingual (built on Qwen2.5-VL) \\
\hline

Task flexibility 
& Retrieval and indexing only 
& Retrieval and indexing only 
& Retrieval and indexing + text matching + code search (via LoRA adapters) \\
\hline

Open-source availability 
& Full (weights, training data, benchmark) 
& Full (weights, code, Wiki-SS corpus) 
& Weights available; Qwen Research License \\
\hline

\end{tabular}
\end{table}

\section{Results and Evaluation}\label{sec2}

To comprehensively assess the three architectures detailed in Section~\ref{sec:core_arch}, this section analyzes their respective metrics concerning retrieval accuracy, latency, storage, and deployment. This evaluation is strictly grounded in shared benchmarks and head-to-head comparisons to ensure an objective analysis.

\subsection{Evaluation Framework: The ViDoRe Benchmark Ecosystem}
The ViDoRe \cite{ref1_colpali} (Visual Document Retrieval) benchmark was introduced with ColPali to evaluate page-level retrieval over visually rich documents, spanning multiple modalities, domains, and languages. ViDoRe Benchmark has since evolved through V2 \cite{ref16_mace2025_vidore_v2} and V3 \cite{ref8_loison2026_vidore_v3} to reduce saturation effects and to better reflect realistic multimodal RAG workloads. Table~\ref{tab:vidore_evolution} summarizes the improvements across the different versions of ViDoRe Benchmarks.

\begin{table}[htbp]
\centering
\caption{ViDoRe Benchmark Evolution from V1 to V3}
\label{tab:vidore_evolution}
\small
\begin{tabular}{|p{2.5cm}|p{3.5cm}|p{3.5cm}|p{3.5cm}|}
\hline
\textbf{Dimension} & 
\textbf{ViDoRe V1 \cite{ref1_colpali} (ColPali, 2025)} & 
\textbf{ViDoRe V2 \cite{ref16_mace2025_vidore_v2} (2025)} & 
\textbf{ViDoRe V3 \cite{ref8_loison2026_vidore_v3} (2026)} \\
\hline

Design goal 
& Page-level VDR benchmark spanning modalities, domains, and languages 
& Raise difficulty beyond V1 saturation 
& End-to-end multimodal RAG evaluation with retrieval and grounding \\
\hline

Datasets 
& 10 tasks (5 academic + 5 practical) 
& 4 datasets described in paper 
& 10 datasets (8 public + 2 private) \\
\hline

Pages 
& 8,310 (sum over tasks) 
& Larger corpora per dataset 
& $\sim$26,000 pages \\
\hline

Queries 
& 3,810 (sum over tasks) 
& Blind contextual and cross-document queries (multilingual translations provided) 
& 3,099 human-verified queries \\
\hline

Languages 
& English + French 
& Queries translated into English, French, Spanish, and German 
& 6 languages per query \\
\hline

Primary metric 
& nDCG@5 
& nDCG@5 
& nDCG@10 \\
\hline

Annotation effort 
& Mixed (including human filtering for practical tasks) 
& Hybrid (blind contextual generation + human-in-loop filtering) 
& $\sim$12,000 hours including relevance labels, bounding boxes, and verified answers \\
\hline

\end{tabular}
\end{table}

\subsection{Head-to-Head Retrieval Comparison}
Table~\ref{tab:vidore_v1_head_to_head} presents the ViDoRe V1 benchmark results as documented in the jina-embeddings-v4 paper.  This comparative analysis assesses different embedding models across several datasets, revealing that jina-embeddings-v4 (late) attains the greatest overall average score of 90.17.  The table indicates an average score of 83.90 (nDCG@5) for colpali-v1.2. The initial ColPali publication indicated a benchmark-wide average of 81.3 (nDCG@5), although it is important to clarify that the authors were assessing the earlier ColPali v1.0 model. The score difference here merely indicates the performance enhancement from v1.0 to v1.2, rather than a reporting inconsistency.

\begin{table}[htbp]
\centering
\caption{Head-to-Head Retrieval Performance on ViDoRe V1 (nDCG@5\%) as Reported by Jina, adapted from \cite{ref35_jina_embeddings_v4}}
\label{tab:vidore_v1_head_to_head}
\scriptsize
\setlength{\tabcolsep}{3pt}
\begin{tabular}{|l|l|c|c|c|c|c|c|c|c|c|c|c|}
\hline
\textbf{Model} & 
\makecell[l]{\textbf{Emb.}\\\textbf{Type}} & 
\textbf{Avg} & 
\textbf{AQA} & 
\textbf{DVQA} & 
\textbf{Info} & 
\textbf{Shift} & 
\textbf{AI} & 
\textbf{Ener.} & 
\textbf{Gov} & 
\textbf{Hlth} & 
\textbf{TabF} & 
\textbf{TQA} \\
\hline

colpali-v1.2 
& \makecell[l]{Multi-vec\\(late int.)} 
& 83.9 
& 78.0 
& 57.2 
& 82.8 
& 79.1 
& 98.1 
& 95.2 
& 94.8 
& 96.7 
& 89.7 
& 68.1 \\
\hline

dse-qwen2-2b 
& Single-vec 
& 85.8 
& 85.6 
& 57.1 
& 88.1 
& 82.0 
& 97.5 
& 92.9 
& 96.0 
& 96.4 
& 93.1 
& 69.4 \\
\hline

jina-v4 (dense) 
& \makecell[l]{Dual-mode\\(single-vec)} 
& 84.1 
& 83.6 
& 50.5 
& 87.9 
& 84.1 
& 97.2 
& 91.7 
& 91.5 
& 94.9 
& 94.5 
& 65.4 \\
\hline

jina-v4 (late) 
& \makecell[l]{Dual-mode\\(multi-vec)} 
& 90.2 
& 89.0 
& 60.0 
& 93.6 
& 92.4 
& 99.3 
& 96.8 
& 97.0 
& 98.4 
& 95.1 
& 80.3 \\
\hline

\end{tabular}
\end{table}

In addition to ViDoRe evaluations, Jina's paper introduces Jina-VDR \cite{ref35_jina_embeddings_v4}, a broader multimodal retrieval benchmark. The benchmark places a stronger emphasis on multilingual capabilities, featuring datasets that encompass up to 20 languages. Table~\ref{tab:jvdr_vs_vidore} provides the average scores comparing model performance across both the Jina-VDR (J-VDR) and ViDoRe benchmarks. On the Jina-VDR benchmark, jina-embeddings-v4 (late) maintains a leading position with an average score of 80.55. In contrast, colpali-v1.2 (late) achieves a score of 63.80 on the same J-VDR benchmark.

\begin{table}[htbp]
\centering
\caption{Jina-VDR vs.\ ViDoRe Averages (as Reported by Jina, adapted from \cite{ref35_jina_embeddings_v4})}
\label{tab:jvdr_vs_vidore}
\small
\begin{tabular}{|l|l|c|c|}
\hline
\textbf{Model} & 
\textbf{Paradigm} & 
\textbf{J-VDR} & 
\textbf{ViDoRe} \\
\hline

colpali-v1.2 (late) 
& Multi-vec 
& 63.80 
& 83.90 \\
\hline

dse-qwen2-2b-mrl-v1 (dense) 
& Single-vec 
& 67.25 
& 85.80 \\
\hline

jina-embeddings-v4 (dense) 
& Dual-mode (single-vec) 
& 73.98 
& 84.11 \\
\hline

jina-embeddings-v4 (late) 
& Dual-mode (multi-vec) 
& 80.55 
& 90.17 \\
\hline

\end{tabular}
\end{table}

Advancing from the ViDoRe V1 and Jina-VDR benchmarks, Table~\ref{tab:mteb_vidore_v3_leaderboard} presents the MTEB ViDoRe V3 leaderboard results (measured in NDCG@10) as reported by the Nemotron ColEmbed V2 paper \cite{ref66_vidore_leaderboard} \cite{ref53_nemotron_colembed_v2}. This comprehensive benchmark assesses model performance across 10 unique, domain-specific tasks, including Computer Science, Energy, Pharma, and Telecom, while also providing an overall average score. The nemotron-colembed-vl-8b-v2 model attains the highest overall average score of 63.42. The model also secures the highest scores across all 10 individual domain categories. While jina-embeddings-v4 demonstrated top-tier performance on the earlier ViDoRe V1 and J-VDR suites, it records a lower average score of 57.52 in the new ViDoRe V3 benchmark.

\begin{table}[htbp]
\centering
\caption{MTEB ViDoRe V3 Leaderboard (nDCG@10), as adapted from \cite{ref66_vidore_leaderboard} \cite{ref53_nemotron_colembed_v2}}
\label{tab:mteb_vidore_v3_leaderboard}
\scriptsize
\setlength{\tabcolsep}{3pt}
\begin{tabular}{|l|c|c|c|c|c|c|c|c|c|c|c|}
\hline
\textbf{Model} & 
\textbf{Avg} & 
\textbf{CS} & 
\textbf{Ener.} & 
\textbf{Fin-En} & 
\textbf{Fin-Fr} & 
\textbf{HR} & 
\textbf{Ind.} & 
\textbf{Phar.} & 
\textbf{Phys.} & 
\textbf{Nuc.} & 
\textbf{Tel.} \\
\hline

nemotron-colembed-vl-8b-v2 
& 63.4 
& 79.3 
& 69.8 
& 67.3 
& 51.5 
& 66.3 
& 56.0 
& 67.2 
& 50.8 
& 53.8 
& 72.0 \\
\hline

nemotron-colembed-vl-4b-v2 
& 61.5 
& 78.6 
& 67.5 
& 65.0 
& 49.0 
& 62.4 
& 53.9 
& 66.1 
& 48.9 
& 52.8 
& 71.3 \\
\hline

llama-nemotron-colembed-vl-3b-v2 
& 59.8 
& 77.1 
& 64.9 
& 64.2 
& 44.4 
& 62.3 
& 51.7 
& 66.0 
& 46.9 
& 50.7 
& 69.7 \\
\hline

jina-embeddings-v4 
& 57.5 
& 71.8 
& 63.5 
& 59.3 
& 46.1 
& 59.5 
& 50.4 
& 63.1 
& 46.6 
& 50.0 
& 64.8 \\
\hline

\end{tabular}
\end{table}

When evaluating the practical application of these models, processing speed is just as critical as retrieval accuracy. The ColPali paper highlights that data ingestion tasks specifically layout detection, OCR, and captioning dominate the runtime in traditional OCR-based pipelines. The researchers quantified this by measuring the average per-page indexing latencies across the ViDoRe benchmark test set. An average Unstructured OCR pipeline requires a total of 7.22 seconds to process one document page. The predominant portion of this duration is utilised during the initial ingestion phases: 0.81 seconds for layout identification, 2.67 seconds for OCR, and 3.71 seconds for captioning. The page encoding process requires only 0.03 seconds. Conversely, vision-based models such as SigLIP and ColPali totally circumvent these resource-intensive ingesting processes, proceeding directly to page encoding. Consequently, SigLIP accomplishes its per-page indexing in about 0.12 seconds. ColPali necessitates a little increased duration of 0.39 seconds per page. Notwithstanding this marginal overhead over SigLIP, ColPali nevertheless realises a substantial efficiency improvement, signifying an estimated 18.5× per-page indexing acceleration relative to the complete 7.22-second OCR pipeline.
\par
In addition to indexing, the assessment also evaluated the efficiency of online query response times. Encoding a query using BGE-M3 requires around 22 milliseconds for 15 tokens. ColPali's query encoding is relatively swift, requiring about 30 milliseconds. While ColPali does introduce a late-interaction overhead during the search phase, this expense is negligible, approximately 1 millisecond for every 1000 pages in the corpus.
\begin{table}[ht]
\centering
\caption{Storage Requirements for 1M Pages (fp16 embeddings) adapted from \cite{ref53_nemotron_colembed_v2} \label{tab:storage_requirements}}

\footnotesize
\setlength{\tabcolsep}{4pt}
\begin{tabular}{|l|c|p{6.5cm}|}
\hline
\textbf{System} & \textbf{Retrieval Style} & \textbf{Storage for 1M Pages} \\
\hline
nemotron-colembed-vl-8b-v2 & Late interaction & 5,897.5\,GB \\
\hline
llama-nemoretriever-colembed-1b-v1 & Late interaction & 8,789.1\,GB \\
\hline
llama-nemotron-embed-vl-1b-v2 & Single-vector & 3.8\,GB \\
\hline
ColPali (float16) & Late interaction & ${\sim}$257.5\,GB (ColPali reports 257.5\,KB per page for DocVQA at float16; scaling to 1M pages gives 257.5\,GB.) \\
\hline
jina-embeddings-v4 (dense) & Single-vector & ${\sim}$4.1\,GB (Jina reports 2,048-d single-vector embeddings. At fp16 (2 bytes/dim): $2048 \times 2 = 4{,}096$ bytes per page, i.e., ${\sim}$4.1\,GB per 1M pages.) \\
\hline
\end{tabular}
\end{table}

When scaling the retrieval pipelines for real-world production tasks, storage constraints quickly come into account as a critical bottleneck, particularly when comparing ColPali to alternatives such as Document Screenshot Embedding (DSE). Table~\ref{tab:storage_requirements} from the Nemotron ColEmbed V2 paper quantifies the storage requirements by calculating the space required to index 1 million document pages using fp16 embeddings.
\par
Late-interaction architectures achieve high accuracy but demand massive disk space. For example, the nemotron-colembed-vl-8b-v2 model requires 5,897.5 GB to store 1 million pages, while the llama-nemoretriever-colembed-1b-v1 requires an even larger 8,789.1 GB. ColPali is significantly more efficient within this late-interaction category, needing approximately 257.5 GB for the same volume (derived from its 257.5 KB per-page footprint on the DocVQA dataset). In contrast, single-vector models have a significantly smaller storage requirement. The single-vector llama-nemotron-embed-vl-1b-v2 requires only 3.8 GB for 1 million pages. 

\begin{table}[htbp]
\centering
\caption{Compression/Efficiency Strategies}
\label{tab:compression_efficiency}
\small
\begin{tabular}{|p{4.5cm}|p{4.5cm}|p{5.0cm}|}
\hline
\textbf{Strategy} & 
\textbf{Applies to} & 
\textbf{What Changes} \\
\hline

Token pooling 
& ColPali-style late interaction 
& Reduce stored patch vectors per page by pooling \\
\hline

Dim.\ projection 4096 $\rightarrow$ 512 
& Nemotron 8B late interaction 
& Reduce embedding dimension \\
\hline

Dim.\ projection 4096 $\rightarrow$ 128 
& Nemotron 8B late interaction 
& Reduce embedding dimension \\
\hline

Precision reduction (fp16/int8) 
& Late interaction / dense 
& Reduce numerical precision \\
\hline

Binary quantization 
& Late interaction / dense 
& 1-bit per element \\
\hline

Matryoshka truncation 
& Jina dense embeddings 
& Truncate embedding dims at inference \\
\hline

\end{tabular}
\end{table}

Nemotron demonstrates, as also present in Table~\ref{tab:compression_efficiency}, that projecting 8B late-interaction embeddings from 4096 down to 512 dimensions cuts storage by 87.5\% while maintaining 96.02\% of retrieval accuracy. A projection to 128 dimensions requires just 3\% of the original storage while keeping 95.36\% of the accuracy. Similarly, Jina utilizes Matryoshka Representation Learning to dynamically truncate its 2048-dimensional single-vector embeddings to 128 dimensions with minimal precision loss.
\par
For late-interaction models, ColPali uses token pooling to reduce the number of stored patch vectors per page and that the relative accuracy gradually decreases as the pooling factor increases. Additionally, Nemotron notes that reducing numerical precision (e.g., float16 to int8) or applying binary quantization (1-bit per element) can drastically shrink storage requirements, potentially by up to 16 times.

\begin{table}[ht]
\centering
\caption{Reranking Modality Effect on ViDoRe V3 (retriever + reranker pipelines) adapted from \cite{ref8_loison2026_vidore_v3}  \label{tab:reranker_modality_effect}}
\footnotesize
\begin{tabular}{|l|l|}
\hline
\textbf{Reranker Modality} & 
\makecell[l]{\textbf{Avg Effect Reported}\\\textbf{in ViDoRe V3}} \\
\hline
Textual reranker & +13.2 NDCG@10 (average) \\
\hline
Visual reranker & +0.2 NDCG@10 (average), degrades performance in 4 datasets \\
\hline
\end{tabular}
\end{table}

However, ViDoRe V3 shows that reranker modality is not a minor implementation.
As shown in Table~\ref{tab:reranker_modality_effect}, adding a textual reranker improves average NDCG@10 by +13.2, whereas adding a visual reranker improves it by only +0.2 and reduces accuracy on four datasets \cite{ref8_loison2026_vidore_v3}.
This gap is better explained as a fine-grained evidence problem than as a simple lack of visual access.
Visually rich documents often encode relevance through layout-dependent semantics, brittle OCR, structured tables, figures, and evidence distributed across multiple local regions \cite{ref9_zhang2025_roles_mllms_vrd_rag}.
A textual reranker can score extracted terms, entities, and numerical values directly, while a visual reranker must recover the same cues from a rendered page image and allocate capacity across layout, whitespace, headings, figures, and non-answer regions.
This limitation is especially important for table-heavy pages, where VLMs still suffer from cell omission, misalignment, and weak spatial or format recognition \cite{ref10_xia2024_spreadsheet_vlm}.
Related evidence from visual table reading also shows that current OCR-free models remain weak on table images, which supports the view that structured textual evidence is still difficult for image-based document models \cite{ref11_gautam2025_tabcomp}.
The weak +0.2 gain from visual reranking therefore points to a concrete research direction.
Future visual rerankers should retain the layout advantages of page-image retrieval, but make the relevance score depend more explicitly on query-relevant text regions, table structure, and localized evidence rather than whole-page visual similarity alone \cite{ref12_sun2026_ziprerank}.

\begin{table}[htbp]
\centering
\caption{Summary of Three Visual Document Retrieval Architectures on Key Dimensions}
\label{tab:summary_vdr_architectures}
\small
\begin{tabular}{|p{2cm}|p{3.5cm}|p{3.5cm}|p{4cm}|}
\hline
\textbf{Dimension} & 
\textbf{ColPali / Late interaction (multi-vec) \cite{ref1_colpali}} & 
\textbf{DSE / Screenshot bi-encoder (single-vec)\cite{ref3_ma2024_dse}} & 
\textbf{Jina-v4 (dual-mode) \cite{ref35_jina_embeddings_v4}} \\
\hline

Core representation 
& Multi-vector patch embeddings + MaxSim 
& Single embedding per page screenshot 
& Either single-vector (dense) or multi-vector (late) \\
\hline

ViDoRe V1 (as reported) \cite{ref1_colpali}
& 81.3 Avg (nDCG@5) in ColPali; 83.90 Avg 
& 85.80 Avg 
& 84.11 (dense) and 90.17 (late) \\
\hline

Jina-VDR (as reported) \cite{ref35_jina_embeddings_v4}
& 63.80 
& 67.25 
& 73.98 (dense) and 80.55 (late) \\
\hline

ViDoRe V3 (MTEB, nDCG@10) \cite{ref8_loison2026_vidore_v3}
& 63.42 (Nemotron 8B) 
& Not reported on V3 in Nemotron table 
& 57.52 (jina-embeddings-v4) \\
\hline

Indexing complexity 
& Single VLM pass per page (no OCR) 
& Single forward pass per page 
& Depends on chosen mode for single-vector (dense) or multi-vector (late) \\
\hline

Query latency signals 
& Query encoding $\sim$30\,ms while late-interaction overhead is $\approx$1\,ms/1000 pages 
& Depends on encoder and ANN only (no MaxSim) 
& Dense mode avoids MaxSim while late mode resembles ColPali \\
\hline

Storage regime 
& Potentially large (multi-vec) 
& Small (single-vec) 
& Small in dense mode and large in late mode \\
\hline

Interpretability 
& Token-to-patch heatmaps (MaxSim) 
& Limited evidence in paper 
& Late mode can provide token-level interactions while dense mode does not \\
\hline

\end{tabular}
\end{table}

We conclude with a summary of the three core Visual Document Retrieval Architectures on key
dimensions, as we see in Table~\ref{tab:summary_vdr_architectures}. Late interaction models, such as ColPali, rely on multi-vector patch
embeddings combined with MaxSim operations. This approach yields strong retrieval performance such as
an 81.3 average (nDCG@5) on the ViDoRe V1 benchmark while maintaining fast query encoding of about
30 ms and offering high interpretability through token-to-patch heatmaps, though it comes at the cost of
potentially large storage. Alternatively, visual document retrieval models such as Document Screenshot
Embedding circumvent text extraction altogether by encoding whole document screenshots into a singular
embedding for each page. This minimises storage needs and reduces query latency attaining an average
score of 85.80 on ViDoRe V1. Ultimately, dual-mode embedding models such as jina-embeddings-v4
provide operational versatility by accommodating both text and image embeddings. Developers may
select the single-vector embedding for a minimal storage footprint (scoring 84.11 on ViDoRe V1) or opt for the
multi-vector embedding to achieve superior performance (90.17 on ViDoRe V1) and token-level interpretability,
thereby tailoring their indexing complexity, latency, and storage requirements to particular deployment
specifications.

\section{Future Research Directions}
The three OCR-free retrieval models discussed in Section~\ref{sec:core_arch} validate the feasibility of end-to-end retrieval for visually rich documents. Despite recent progress, more demanding benchmarks such as ViDoRe v3 \cite{ref8_loison2026_vidore_v3} reveal that enterprise-grade retrieval is still far from solved. With this section, we aim to address the most important limitations and outline the most promising near-term research frontiers.

\subsection{Current Limitations Across OCR-Free Visual Document Retrieval Methods}
The dominant bottlenecks of OCR-Free Visual Document Retrieval Methods are:
\begin{enumerate}
    \item \textbf{High Multi-vector storage requirement:} Even with careful engineering, late-interaction retrieval can incur orders of magnitude higher storage than single-vector retrieval. Nemotron v2 \cite{ref53_nemotron_colembed_v2} quantifies this explicitly, that compared to a single-vector index requiring 3.8 GB per 1M pages, a late-interaction indexing can require up to 8,789.1 GB, which is about 2312 times more than single-vector embeddings storage.
    \item \textbf{Evidence grounding is far behind retrieval:} ViDoRe V3's \cite{ref8_loison2026_vidore_v3}
        evidence-localization F1 scores ($\leq$\,0.089) versus human agreement (0.602)
        show that where the answer is on the page remains largely unsolved.

    \item \textbf{Multilingual generalization is a systemic weakness:} MIRACL-VISION \cite{ref12_osmulski2025_miracl_vision} evaluation benchmark demonstrated that large multilingual gaps for visual retrievers relative to text-based baselines still exist.
    \item \textbf{The reranking gap is the high-leverage open problem:} The significant disparity in NDCG@10 performance on the ViDoRe v3 benchmark, where the textual pipeline yields a +13.2 improvement compared to a mere +0.2 for visual rerankers, demonstrates that multimodal pipelines still depend heavily on robust text rerankers to achieve peak retrieval accuracy.
    \item A shared limitation across ColPali series, DSE (Single-Vector) series, and Jina Embeddings-v4 is the inability to perform cross-page, multi-hop reasoning, as all three models treat pages independently. As a consequence, when procedural steps are fragmented across several pages, these models generally fail to piece together a complete and chronologically ordered sequence.
    \item One of the issues that models such as ColPali face is the failure to correlate the semantic equivalence between abbreviations and their fully expanded forms. For example, ColPali may successfully retrieve relevant context when queried with the word 'doctor,' and yet fail when the abbreviation 'Dr.' is used. This behaviour is rooted in the ColBERT’s late-interaction mechanism which is at the core of ColPali's retrieval architecture which fail to correlate the abbreviations with their expanded forms.
\end{enumerate}

\subsection{Research Frontiers Likely to Define the Next Visual Document Retrieval Generation}
The aforementioned limitations have motivated active research in three domains, which will likely define the next generation of Visual Document Retrieval:

\subsubsection{Sub-page Retrieval and Spatial Grounding}
To advance beyond basic page retrieval, the field must move toward jointly evaluating and optimizing retrieval at both the page and region/layout levels. Benchmarks like MMDocIR \cite{ref9_dong2025_mmdocir} evaluate retrieval across long documents by explicitly targeting specific layout elements such as figures, tables, and charts rather than treating the entire page as a single unit. Consequently, future OCR-free VDR architectures must treat fine-grained region retrieval as a first-class objective. Whether by retrieving specific regions directly or by initially retrieving pages and subsequently generating region-level evidence, we can accurately pinpoint whether a model is truly pinpointing the correct information or merely surfacing adjacent context.

\subsubsection{Graph-Structured Retrieval for Cross-Page Reasoning}
Embedding retrieval can identify relevant pages, but a vector index does not explicitly encode cross-page identity, evidential support, or source provenance. It cannot directly represent that an entity introduced on one page is the same entity quantified in a later table, or that a figure on one page supports a claim made elsewhere. This weakens multi-hop reasoning when evidence is distributed across pages and modalities \cite{ref70_wan2025_mmgraphrag} \cite{ref71_yuan2025_mkg_rag} . Text-only GraphRAG \cite{graphrag} addressed the corresponding corpus-level problem by constructing an entity knowledge graph, generating community summaries, and aggregating community-level responses for global questions. Multimodal graph-structured retrieval extends this principle to rendered document pages, visual entities, figures, tables, and spatially grounded evidence.

\begin{figure}[h!]
    \centering

    \begin{subfigure}[t]{\linewidth}
        \centering
        \includegraphics[width=\linewidth]{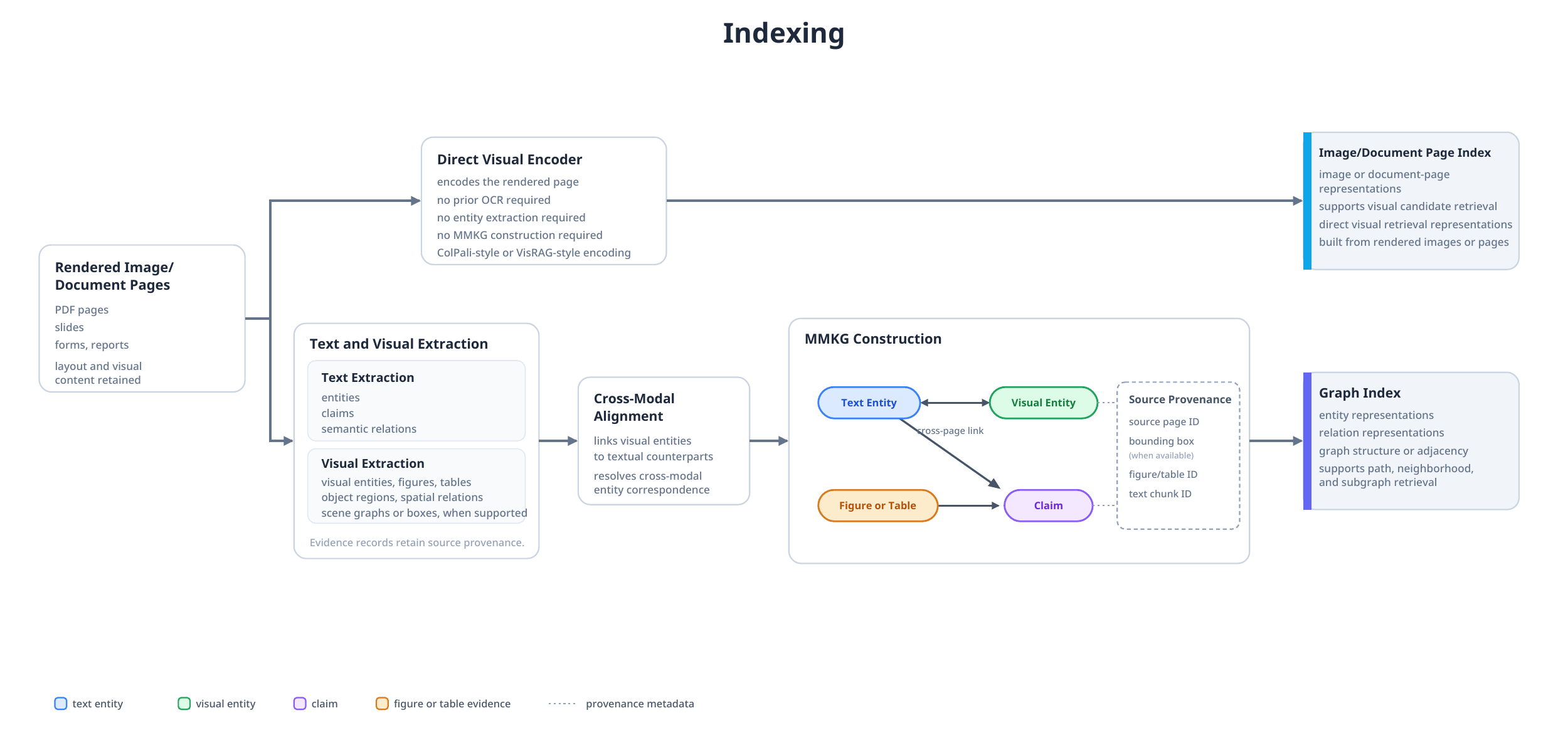}
        \caption{Parallel visual and graph indexing.}
        \label{fig:graph_indexing}
    \end{subfigure}

    \vspace{0.8em}

    \begin{subfigure}[t]{\linewidth}
        \centering
        \includegraphics[width=\linewidth]{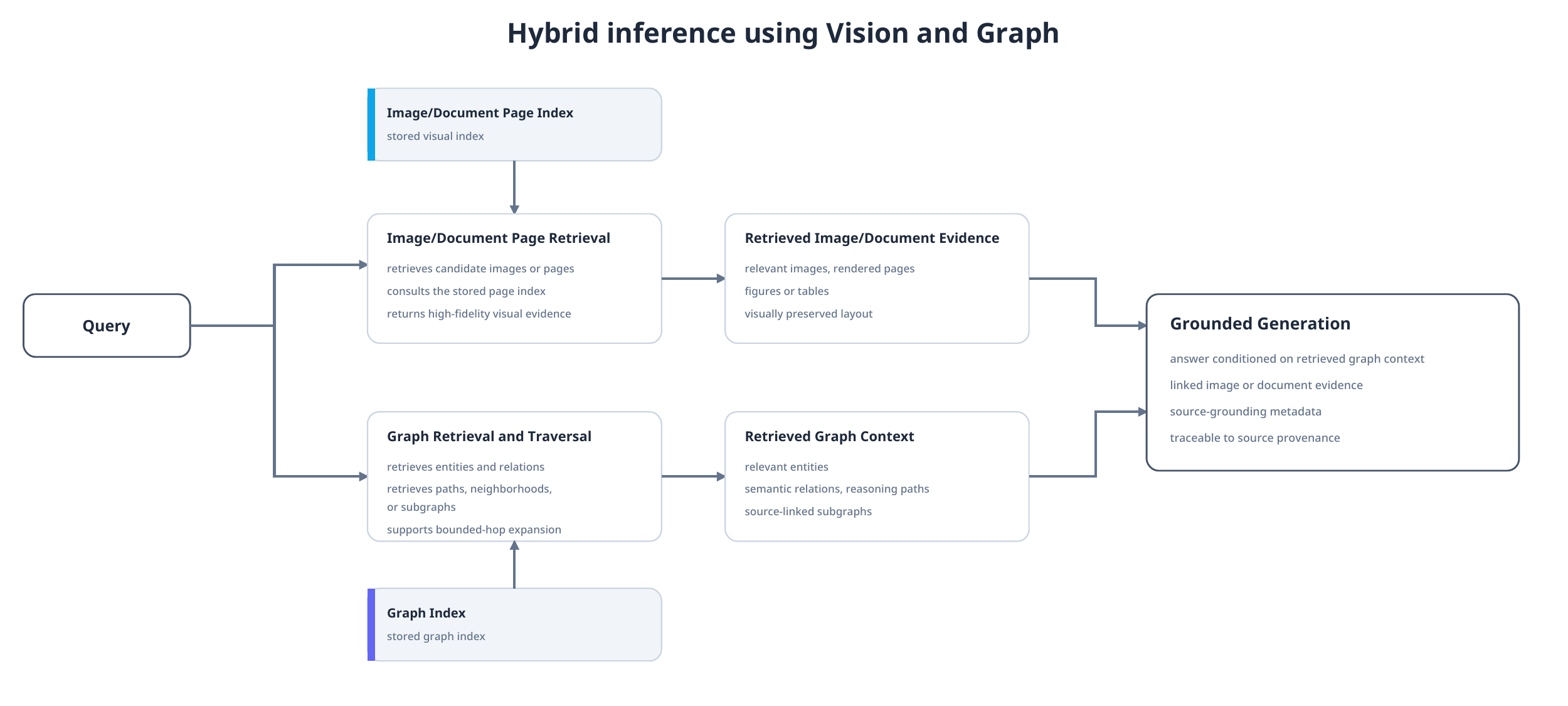}
        \caption{Hybrid inference using visual and graph evidence.}
        \label{fig:hybrid_generation}
    \end{subfigure}

    \caption{Graph-structured retrieval for cross-page reasoning.
    (a) Rendered images or document pages are processed through parallel
    visual-indexing and MMKG-indexing nodes.
    (b) At inference time, image or document-page evidence and graph
    context are retrieved independently and supplied for grounded generation.}
    \label{fig:graph_structured_retrieval}
\end{figure}

Figure~\ref{fig:graph_structured_retrieval} presents an architecture for
indexing and hybrid inference in a multimodal graph-based pipeline.
During indexing, rendered images or document pages feed two parallel
branches, as shown in
Figure~\ref{fig:graph_structured_retrieval}\subref{fig:graph_indexing}.
The visual branch directly encodes rendered pages and stores image or
document-page representations for retrieval. ColPali produces multi-vector
representations directly from document-page images without requiring an
OCR-first indexing pipeline. VisRAG~\cite{ref17_yu2025_visrag} similarly embeds document
pages as images using a vision-language model and retrieves those images
for generation, thereby avoiding information loss introduced by text-first
parsing.

The graph branch performs textual and visual extraction before Multi-Modal Knowledge Graphs (MMKG) construction. MegaRAG \cite{ref69_hsiao2025_megarag} represents each page using text, figure images, table images, and a full rendered page, then applies a Multimodal Large Language Model (MLLM) to extract page-level entities and relations. Its full-page rendering supplies layout context, while figures and tables can participate as graph entities. MMGraphRAG \cite{ref70_wan2025_mmgraphrag} constructs visual structure through scene graphs and integrates it with a text-based knowledge graph. mKG-RAG \cite{ref71_yuan2025_mkg_rag} constructs document-level textual and visual graphs and uses vision-text matching to align modality-complementary entities and relations. These mechanisms preserve object-level, figure-level, table-level, and relation-level evidence instead of reducing an entire page to a single caption.

The MMKG provides the explicit structure required for cross-page reasoning. Zhu et al. \cite{ref67_zhu2024_mmkg_survey} distinguish attribute-centric MMKGs, where images are attributes of symbolic entities, from node-centric MMKGs, where visual items are graph nodes that can participate directly in relations. The node-centric representation is useful when a figure, table, scan, or visual object must support a claim or align with a textual entity. MMGraphRAG implements cross-modal entity linking through SpecLink, which combines semantic similarity with structural evidence, generates alignment candidates through spectral clustering, and performs final entity selection with an LLM \cite{ref70_wan2025_mmgraphrag}. mKG-RAG instead associates visual objects and visual relations with textual graph elements through MLLM-based vision-text matching and retains the matched image regions as source-grounding metadata \cite{ref71_yuan2025_mkg_rag}. In Figure~\ref{fig:graph_structured_retrieval}\subref{fig:graph_indexing}, source page, bounding-box, figure or table, and text-chunk identifiers are therefore shown as provenance metadata rather than universal semantic nodes.

At query time, the visual and graph indexes support complementary retrieval to generate relevant information, as shown in Figure~\ref{fig:graph_structured_retrieval}\subref{fig:hybrid_generation}. Image or document-page retrieval returns visually preserved source evidence, while graph retrieval returns relevant entities, relations, paths, neighborhoods, or subgraphs. MegaRAG separately indexes page images, entities, and relations, retrieves page and graph evidence, and combines the resulting information during answer generation \cite{ref69_hsiao2025_megarag}. mKG-RAG uses a staged implementation: document retrieval first narrows the search space, then the preconstructed subgraphs of the selected documents are merged into a query-specific graph for entity, relation, and bounded-hop subgraph retrieval.

Reported results indicate that the graph component contributes beyond visual or chunk retrieval alone. MegaRAG reports 64.85\% on SlideVQA(2k), compared with 27.66\% for LightRAG \cite{lightrag}, and its ablation identifies removal of MMKG retrieval as the largest performance reduction among the tested variants. On the 1,114-instance CMEL benchmark, MMGraphRAG reports 51.8\% micro-accuracy and 59.2\% macro-accuracy for SpecLink. Relative to DBSCAN, the strongest clustering baseline, these values correspond to relative gains of approximately 15\% and 28\%, or absolute gains of 6.6 and 13.1 percentage points. The complete MMGraphRAG system reports 76.8\% overall accuracy on DocBench and 88.7\% on its multimodal questions \cite{ref70_wan2025_mmgraphrag}. In a separate comparison on MMLongBench, it reaches 35.1\% on unanswerable questions, compared with 5.8\% for M3DocRAG \cite{M3DocRAG}, as reported in \cite{ref70_wan2025_mmgraphrag}. mKG-RAG reports 36.3\% on E-VQA and 40.5\% on InfoSeek \cite{ref71_yuan2025_mkg_rag}. Replacing graph retrieval with chunk retrieval reduces its accuracy by 8.1 percentage points on E-VQA and 7.5 points on InfoSeek \cite{ref71_yuan2025_mkg_rag}.

 Document-level graph construction can be performed offline in mKG-RAG, while document retrieval, graph retrieval, and answer generation can remain online \cite{ref71_yuan2025_mkg_rag}. Graph-structured retrieval is therefore most appropriate for stable, frequently queried collections where cross-page evidence aggregation and source traceability are required as the cost drastically increases with Knowledge Graphs. This can be particularly valuable in production environments where accuracy is critical, as incorrect information may distort KPIs and projections or lead to significant financial losses. For local questions that are already resolved by a small set of visually retrieved pages, direct image or document-page retrieval may be sufficient.

\subsubsection{Agentic and Iterative Retrieval with Visual Perception Actions}
The complexity of visually rich unstructured documents has shown that in order to get a grounded answer, current single-shot and even top-k retrieval methods have become increasingly insufficient. To address this, VRAG-RL \cite{ref72_wang2025_vrag_rl} suggests visual RAG optimized with reinforcement learning. It defines a “visual-perception” action space that includes cropping and scaling of the images to collect evidence in order to generate grounded answers. Future Visual Document Retrieval architectures will likely resemble autonomous agents that iteratively retrieve, zoom, and fetch evidence from multiple documents rather than relying on a single retrieval.

\section{Conclusion}
This chapter has discussed visual document retrieval methods from its theoretical foundations to its current research frontiers. The central argument throughout has been that visually rich documents are deliberately designed visual artifacts. The information is encoded not only in text but also in spatial layout, typographic hierarchy, tabular structure, and graphical elements. Retrieval methods that ignore this visual structure are fundamentally limited. When an OCR pipeline misreads text, drops a figure caption, or fragments a table into unrelated chunks, retrieval is forced to work with damaged evidence. That damage then compounds through chunking, embedding, and generation.
\par
We established the necessity of vision-first retrieval by identifying the failure of classical RAG approaches applied to visually rich documents. By revisiting the evolution of foundation models, from early word embeddings to vision language models like CLIP and Flamingo, we demonstrated how OCR-free retrieval became both feasible and practical. We then analyze three major architectural approaches that cover most current design choices.
\begin{itemize}
    \item \textbf{Multi-vector late interaction:} Pioneered by ColPali, this approach retains patch-level embeddings to deliver strong fine-grained matching and interpretability, though it requires significant storage.

    \item \textbf{Dense single vector embedding:} Document Screenshot Embedding, condenses an entire page screenshot into a singular vector. In the production environments, the model’s deployment is simple and is well-suited to environments where storage capacity is constrained.
    \item \textbf{Unified dual mode retrieval:} Models like Jina embeddings v4 bridge the gap by supporting both single-vector and multi-vector embeddings.
\end{itemize}
Three lessons emerge from our study of the three visual document retrieval methods:
\begin{itemize}
    \item \textbf{The OCR bottleneck is effectively resolved for retrieval over visually rich documents:} Providing raw page image of a visually rich document into vision document retrieval models generates embeddings that equal or surpass OCR-based methods, while also removing many document preprocessing steps. 
    \item \textbf{The choice of vision document retrieval models is driven by deployment constraints:} 
No single vision document retrieval model dominates across everything. ColPali will be able to handle spatial correlation very well, but the infrastructure overhead is substantial. Single vector retrieval models such as DSE keep storage costs low but might fail to provide correct result for languages apart from English if not fine-tuned. The appropriate use of the vision document retrieval models depends on the use case, what resources are realistically available, and the nature of the queries the model is expected to serve.
    \item \textbf{Enterprise-grade retrieval remains an open research problem:} As benchmarks such as ViDoRe progressed towards more challenging, enterprise-focused data, performance disparities increased. This indicates that real-world documents challenge models in ways that curated benchmarks frequently fail to capture, particularly with tables, multi-page evidence, multilingual material, and complicated layout based documents.

\end{itemize}
Visual document retrieval signifies a fundamental re-evaluation of information processing.  By perceiving documents as “visual artifacts” instead of a container that contains only extractable text strings, we enhance the pipeline comprehension to better reflect human reading practices.  The most significant near-term research directions focus on grounding and robustness rather than solely on enhancing embedding quality. A visual document retrieval system that works in practice has to go beyond returning a relevant document. It should retrieve the right page, pinpoint the region on that page where the answer lives, and surface evidence that can be verified and cited. It also has to handle diverse document formats at scale and not fall apart when queries are vague or deliberately adversarial.
Progress in this area over the past eighteen months has been rapid, but the field is far from mature. As these models grow more capable, the distance between how a human reads a document and how a machine processes one will shrink. Closing that gap entirely, though, is a problem that will likely take considerably more time.

\bibliography{ref}

\end{document}